\def\arxivversion{}
\AtBeginDocument{%
  \author{Sumin Hu \quad Yukang Cao \quad Rahul Moorthy Mahesh \quad Volkan Isler\\
  The University of Texas at Austin}%
  \hypersetup{pdfauthor={Sumin Hu, Yukang Cao, Rahul Moorthy Mahesh, Volkan Isler}}%
}

\documentclass[10pt,twocolumn,letterpaper]{article}

\ifdefined\arxivversion\usepackage[pagenumbers]{cvpr}\else\usepackage[review]{cvpr}\fi %
\newcommand{\StepBudget}{\ifdefined\arxivversion 250\else 500\fi}
\newcommand{\arxivor}[2]{\ifdefined\arxivversion#1\else#2\fi}

\usepackage{cuted} %

\usepackage{currfile} %

\usepackage{caption} %

\usepackage{amsmath,algorithm,algpseudocode}
\usepackage{colortbl}

\usepackage{xspace}
\newcommand{\OurMethod}{C-WARP\xspace}

\definecolor{cvprblue}{rgb}{0.21,0.49,0.74}
\usepackage[pagebackref,breaklinks,colorlinks,allcolors=cvprblue]{hyperref}

\def\paperID{} %
\def\confName{CVPR}
\def\confYear{2027}

\title{
C-WARP: Confidence-Aware World-Action-Reward Prediction \\for Long-Range Visual Servoing on Nonholonomic Robots
}

\begin{document}
\maketitle
\begin{abstract}
Imagine a mobile robot equipped with a camera is given a single image and must drive to the pose implicitly specified by the image. As the robot moves, the scene in the image can go out of sight, and non-holonomic motion constraints make this problem hard for classical visual servoing methods. We present \OurMethod{} (Confidence-Aware World-Action-Reward Prediction), a long-range visual servoing method that decides when to pursue an estimated goal pose, when to seek better visual evidence, and when to stop. \OurMethod{} localizes the goal image in a visual SLAM map, so the estimate survives visibility loss and improves as views accumulate. Early estimates can be wrong, however, and neither match count nor pose covariance tells the robot which ones to trust. We therefore learn a model that predicts the probability that an estimate lies within a given distance of the goal. The robot pursues an estimate when it is confident of the goal pose. When no estimate qualifies, the robot uses monocular depth from the goal image as a world model to predict the information-gain reward of each candidate action, and takes the most informative one. In contrast to existing methods which focus solely on the target-pose covariance, \OurMethod{} actively seeks out poses which simultaneously improve  feature quality and reduce goal-pose uncertainty.  Across 1,200 start--goal pairs in two Gaussian Splatting scenes, \OurMethod{} succeeds 15.0 percentage points (pp) (84.3\% vs.\ 69.3\%) and 16.7\,pp (77.7\% vs.\ 61.0\%) more often than our baseline method. We also deploy \OurMethod{} on a 1/5-scale car-like robot with all computation onboard and demonstrate its practical applicability.
\vspace{-4mm}
\end{abstract}

\section{Introduction}

\begin{figure}[t]
    \centering
    \includegraphics[width=\linewidth]{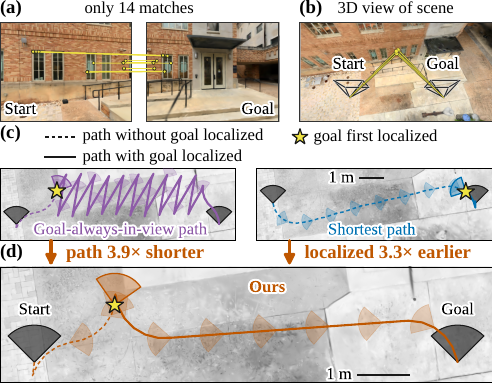}
    \vspace{-3mm}
    \caption{\textbf{Long-range visual servoing of a car-like robot to a goal image.}
    \textbf{(a, b)}~The start and goal views share only 14 matches.
    \textbf{(c)}~A path that always keeps the goal in view localizes the goal early, but is long. A shorter path exists, but the robot cannot plan it: the goal is localized only near the end (star).
    \textbf{(d)}~The robot should localize the goal early, then take the short path, like ours. Ours localizes the goal 3.3$\times$ earlier than the shortest path, on a path 3.9$\times$ shorter than the goal-always-in-view path.}
    \label{fig:1-motivation}
    \vspace{-3mm}
\end{figure}

Visual servoing is the task of steering a robot to the pose of a goal image~\cite{hutchinson1996tutorial,chaumette2006visual}. In this work, we consider a  challenging visual-servoing setting: a non-holonomic, car-like robot operating in a large and complex environment with obstacles. A major challenge in this setting is that due to motion constraints, the robot 
 cannot always keep the initial features in view~\cite{murrieri2004hybrid,li2022bridging}. For example, in a situation such as Fig.~\ref{fig:1-motivation}~(a--b), the goal pose is obtained by translating the initial pose to the right. However, a car cannot go sideways, so it must essentially perform parallel parking which can cause loss of features. Furthermore, the initial view may share only a few features with the goal image (Fig.~\ref{fig:1-motivation}~(a)), so the first goal pose estimate is coarse and improves only as the robot sees more of the goal.

Prior work handles the loss of view in two ways. Some methods try not to lose the features~\cite{murrieri2004hybrid,bhattacharya2007optimal,salaris2010shortest,lopeznicolas2010homography,widyotriatmo2015configuration}, so the robot localizes the goal early but stays on a long path (Fig.~\ref{fig:1-motivation}~(c), left). The ideal shortest path to the goal (Fig.~\ref{fig:1-motivation}~(c), right) is much shorter, but the robot cannot plan it: the camera turns away from the goal, so the robot localizes the goal only when it is almost there. Other methods let the features go and drive to a stored goal pose~\cite{velasco2024vikihyco,li2022bridging}, but the robot must first be able to trust that pose. This leads to a key question: \emph{Could a robot prioritize the shorter path 
, potentially sacrificing visual overlap, 
after being sufficiently confident in its goal estimate? If so, what does being sufficiently confident mean?}

Fig.~\ref{fig:1-motivation}~(d) shows the answer we aim for: a short move focused on localizing the goal confidently, then a short path to the estimate. We present \OurMethod, which goes further and chases the goal while still uncertain. To do so, \OurMethod learns to predict how far off a goal pose estimate is. ``Sufficiently confident'' then depends on distance.

Our first contribution is this \textbf{distance-adaptive confidence}. Whereas prior methods threshold a match count or match confidence~\cite{wasserman2022lastmile,krantz2023navigating,lei2024instance}, our classifier predicts the probability that an estimate is within a given distance of the goal, 8.7 percentage points (pp) more accurately than the PnP covariance on the unseen Cathedral. With it, we make chasing adaptive to distance. The robot chases an estimate when the classifier is confident that the estimate is closer to the goal than to the robot. A step toward such an estimate brings the robot closer to the goal. As a result, 67--77\% of chase steps approach the goal, up from 54\%. At arrival, the robot stops only if the classifier is confident that the estimate is within the accuracy required for success, which reduces Courtyard wrong stops from 14.1\% to 0.9\%.

Our second contribution is \textbf{active goal localization}, formulated as model predictive control (MPC). When no estimate is accurate enough to chase, \OurMethod scores each candidate trajectory by how much its future views are predicted to reduce the goal pose covariance. For this prediction, the depth of the goal image~\cite{depthanything3}, a monocular depth estimate~\cite{ranftl2022robust,yang2024depthv2}, acts as a world model~\cite{ha2018world,koh2021pathdreamer,bar2025navigation}, so it also includes goal features not yet mapped. This contribution raises success by 10.0\,pp on Courtyard and 5.2\,pp on Cathedral.

Both need a goal pose estimate that remains when the goal is out of view. Unlike other methods that infer the goal pose from a limited number of views~\cite{wasserman2022lastmile,deng2026anyimagenav}, we aggregate 2D--3D matches from all SLAM keyframes, as in incremental structure from motion~\cite{schoenberger2016sfm}. The estimate thus improves with each view, to 5\,cm and 0.2$^\circ$. Overall, \OurMethod succeeds 15.0\,pp (Courtyard) and 16.7\,pp (Cathedral) more often than SLING~\cite{wasserman2022lastmile} in Gaussian Splatting scenes, and runs onboard a 1/5-scale car-like robot.

\section{Related Work}
\label{sec:related}

A robot that must reach the pose from which a goal image was taken has to answer three questions: (i) where the goal is, (ii) when to trust that answer enough to drive to it, and (iii) where to move when it cannot trust it yet.
Visual localization, image-goal navigation and active perception each answer part of these questions; we review them in that order and say where our method departs from each.

\noindent\textbf{Estimating the goal image pose.}
To estimate the goal image pose, visual servoing and image-goal navigation methods build a dedicated perception pipeline~\cite{huh2022wide,siddique2026gsprm,jiao2024litevloc,deng2026anyimagenav,guo2025iglnav}.
Li \etal~\cite{li2019general,li2022bridging} design a SLAM system for servoing in which the goal image is a keyframe, put into the factor graph. Our most related work, SLING~\cite{wasserman2022lastmile}, solves PnP against the current camera image only, so SLING has no goal pose estimate when the goal is out of view.
However, a standard SLAM system already localizes images: relocalization matches the current camera image to keyframes and solves PnP against the SLAM map points~\cite{campos2021orbslam3}.
We relocalize the goal image at each new keyframe and pool the resulting 2D--3D matches.
Keyframes arrive one at a time, so the pooled 2D--3D matches grow as in incremental structure from motion~\cite{schoenberger2016sfm}.
The goal image never joins the SLAM map~\cite{castle2011keyframe}, so the SLAM system stays unchanged.
Thus, a robot with an off-the-shelf keyframe SLAM system needs no dedicated perception pipeline.
The goal image is one more image to relocalize, but none of the visual servoing or image-goal navigation methods we read relocalizes the goal image.
The goal pose estimate remains when the goal is out of view and improves with each new view of the goal.

\begin{figure*}[t!]
  \centering
  \includegraphics[width=\textwidth]{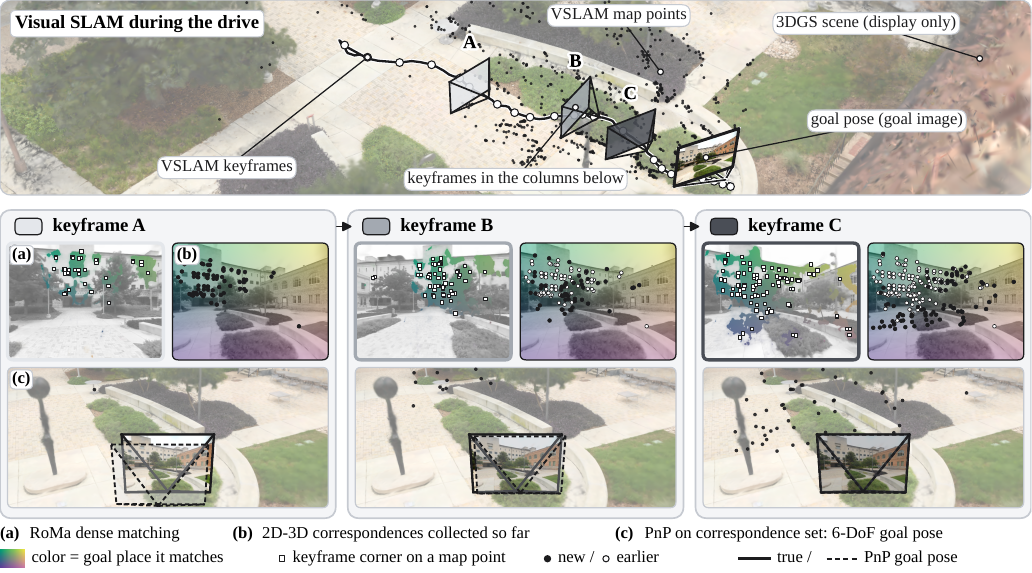}
  \caption{\textbf{Goal localization over time.}
  Top: during the drive, Visual SLAM builds a map (black dots) from keyframes (circles); keyframes A, B and C are shown
  in the columns below. The goal image is drawn at the goal pose. The 3D Gaussian splatting scene is for display only.
  (a)~RoMa matches the keyframe to the goal image densely: each pixel takes the color of the goal location it matches
  (faded: certainty below $\tau$). Keyframe corners on map points (squares) give 2D--3D correspondences.
  (b)~Goal corners with a correspondence so far; filled dots are new since the previous column.
  (c)~PnP on the set gives the goal pose (dashed) beside the true goal pose (solid). As more frames have the goal in view, we get more accurate goal pose estimates.}
  \label{fig:goal_localization}
  \vspace{-3mm}
\end{figure*}

\noindent\textbf{Deciding when to trust a goal pose.}
Image-goal and object-goal navigation methods typically split a run into exploration, which searches for the goal, and exploitation, which drives to the goal~\cite{wasserman2022lastmile,krantz2023navigating,lei2024instance,deng2026anyimagenav,chang2024goat,chaplot2020object,gervet2023navigating}.
Image-goal methods switch to exploitation by thresholding match counts~\cite{wasserman2022lastmile}, summed match confidence~\cite{krantz2023navigating}, distance-dependent match counts~\cite{lei2024instance}, or predicted goal-pose confidence~\cite{deng2026anyimagenav}.
The deeper problem is the choice of signal: match quality indicates whether the goal is in view, not how far off the goal pose estimate is.
Pose covariance models small noise on correct matches and can be confident despite wrong matches~\cite{Gupta2021}, while Ferranti et al.~\cite{ferranti2020} predict whether a pose is correct rather than its error.
We instead learn how far off the estimate is likely to be, allowing the robot to decide in meters of goal error.
This allows the robot to choose promising estimates to refine or start driving towards an estimate even before it is exact.
The predicted error also provides a check before stopping, reducing stops at wrong estimates (\cref{tab:rejection}).

\noindent\textbf{Model Predictive Control (MPC) for goal-pose uncertainty reduction.}
Active sensing has been used to reduce the uncertainty of a tracked target's position~\cite{tokekar2011active,vanderhook2014cautious,vanderhook2015cooperative} and of a robot's own pose and map~\cite{placed2023survey,li2025actloc}, whereas we reduce the uncertainty of a goal photo's pose.
Works that search for a goal photo's pose turn a camera within a panorama~\cite{ishikawa2023findview} or move a virtual camera~\cite{wang2026planning,wang2023nerfibvs}, so they are not bound to a robot body and need not consider which paths a robot can drive.
Since our camera is rigidly attached to a ground robot, we formulate view choice as MPC that scores each drivable path by the expected uncertainty reduction along it.
Coastal navigation~\cite{roy1999coastal} and SLAP~\cite{AghaMohammadi2018SLAP} also plan paths under uncertainty, but they minimize one cost that sums path cost and the uncertainty of the robot's pose, and active SLAM requires a manually tuned weight between path length and map or pose uncertainty~\cite{placed2023survey}.
Our MPC instead scores paths by one objective at a time and switches between exploration, reducing goal-pose uncertainty, and driving to the estimated goal, so no weight between different objectives needs tuning.
We additionally use negative evidence, such as a view whose features fail to match the goal photo, to lower the probability of every goal pose in that view's field of view (\cref{Sec:Method}).
Object search uses negative evidence in the same way~\cite{ye_tsotsos_1999,cos_pomdp_2022}, whereas BEINGS~\cite{beings_2024} applies it only to the robot's own cell.

\vspace{-2mm}
\section{Method} \label{Sec:Method}

\OurMethod localizes the goal image in the map that visual SLAM builds (\cref{sec:goal_localization}), predicts how far off that goal pose estimate is likely to be (\cref{method:judging-goal-estimates}), and uses the prediction to choose between covering new views, making the estimate more certain, and chasing it (\cref{method:belief-Exploration,method:modes,method:state-machine}).

\subsection{Goal Estimation}
\label{sec:goal_localization}

We estimate the goal pose inside the map that visual SLAM builds during the drive
(Fig.~\ref{fig:goal_localization}, top). The goal image is a camera at an unknown 6-DoF pose $T_g$ in the map frame,
and the robot needs $T_g$ even when the goal is out of view. A stereo visual SLAM system~\cite{campos2021orbslam3}
gives the keyframe poses and a map of 3D points. We use no prebuilt map: the goal pose comes from correspondences
between the goal image and the map built so far.

\noindent \textbf{Dense matching.}
Each new keyframe is densely matched to the goal image using RoMa~\cite{edstedt2024roma} (Fig.~\ref{fig:goal_localization}a). For each keyframe corner with RoMa matching certainty $\geq \tau = 0.3$, we select the nearest goal-image ORB corner~\cite{rublee2011orb} within 8 pixels, discarding unmatched corners. If the keyframe corner corresponds to a map point $X_j$ projecting within 3 pixels of it, we obtain a 2D--3D correspondence $(u_i, X_j)$, where $u_i$ is the matched goal corner.

\noindent \textbf{Collecting correspondences.}
Correspondences from every keyframe go into one set $\mathcal{C}_t$, growing as the robot drives
(Fig.~\ref{fig:goal_localization}b). A correspondence stores the map point, not its position, so it follows map
corrections. 

\noindent \textbf{Goal pose.}
Each goal corner keeps the map point that the most keyframes tied it to. We run
PnP-RANSAC~\cite{fischler1981ransac,lepetit2009epnp} on these correspondences and get the goal pose and its
covariance (Fig.~\ref{fig:goal_localization}c):
$
  \big(\hat{T}_g(t),\, \Sigma_g(t)\big) = \mathrm{PnP}\big(\mathcal{C}_t\big)
$.
Fig.~\ref{fig:goal_localization}c shows the estimate moving toward the true goal pose as the set grows.

\subsection{Goal Selection, Pursuit, and Stopping Classifier}
\label{method:judging-goal-estimates}

A classifier predicts how far off a goal pose estimate is likely to be.
The robot uses that prediction three times: to pick the estimate to chase, to decide when to chase it, and to decide whether to stop on arrival.

\noindent
\textbf{What to Chase.}
To drive to the goal without keeping the goal in view, the robot has to decide which goal pose estimate to trust.
PnP reports a covariance $\Sigma=\sigma^2(\sum_i J_i^\top J_i)^{-1}$ 
is not a good representation of the goal pose error (see \cref{tab:covariance_sigma})~\cite{arana2020,Gupta2021,li2019integrity,zheng2025line,chen2021monorun}.

We therefore add two cues, the \emph{inlier count} and the \emph{inlier spread}.
We use the PnP inlier count $n$ because every inlier adds information to $\Sigma$. 
The inlier spread is $s = \sqrt{2}\,\det(S)^{1/4}$, where $S$ is the $2 \times 2$ covariance of the inlier pixel positions in the goal image.
Wider spread constrains rotation (\cref{app:goal_pose_covariance_theory}).
So that a few inliers cannot inflate $s$, we drop 10\% of the inliers, one at a time, removing the inlier with the largest Mahalanobis distance from the center of the remaining inliers.
The covariance enters as its radius $r = (\det \Sigma_{\text{pos}})^{1/6}$, the per-axis standard deviation of an isotropic covariance with the same ellipsoid volume.

A small MLP with two hidden layers of 16 units maps the three cues to probabilities for ten ranges of the position error, with bin edges at 0.25, 0.5, 1, 2, 3, 5, 10, 15, and 20\,m (\cref{app:PoseClassifier}).
From these we infer $P(\text{error} \le \alpha)$, the probability that the error is within a distance $\alpha$.
The robot trusts an estimate to within $\alpha$ when $P(\text{error} \le \alpha)$ is high, and the smaller the $\alpha$ at which this holds, the better the estimate.
The two tests below differ only in the $\alpha$ they ask for.

\noindent
\textbf{When to Chase.}
The robot chases an estimate when $P(\text{error} \le \alpha) > 0.7$ with $\alpha = d$, the distance from the robot to the estimate.
Whenever the error is in fact smaller than $d$, a short step toward the estimate brings the robot closer to the true goal, even when the error itself is large.
The accuracy the test asks for thus adapts as the robot moves: far from the estimate, a coarse estimate passes, and close to it, only a precise one does.
The robot therefore does not wait for a sure estimate: it starts driving on a coarse one and the test tightens as it closes in, which a fixed threshold on a match signal cannot do.
Chase steps that pass the test bring the robot closer to the true goal more often than chasing every estimate does (\cref{fig:chase_distance}).
Within 3\,m of the estimate we stop tightening the test and use $\alpha = \max(d, 3\,\text{m})$: driving the last few meters to an estimate and checking it on arrival costs little time.
That check on arrival is what decides when to stop.

\noindent
\textbf{When to Stop.}
The robot stops at a goal pose estimate. The run succeeds only if that estimate is right.
Without a verifier, a wrong estimate cannot be corrected. At a wrong arrival, the robot has no reason to move. 
No new views, no new 2D--3D correspondences, and no evidence against the estimate come in.
Therefore, we check every arrival with the classifier.
The robot stops only if $P(\text{error} \le \alpha_{\text{stop}}) \ge \beta_{\text{stop}}$, with $\alpha_{\text{stop}} = 0.5$\,m, the position accuracy a successful run requires, and $\beta_{\text{stop}} = 0.7$.
Otherwise, it rejects the arrival, removes the estimate from its set of goal pose estimates, and goes back to choosing other modes of runs\textbf{}.

\subsection{Active Goal Localization}
\label{method:belief-Exploration}
When no goal pose estimate is good enough to chase, the robot drives to make an estimate more certain.

\begin{figure*}[t!]
  \centering
  \includegraphics[width=\textwidth]{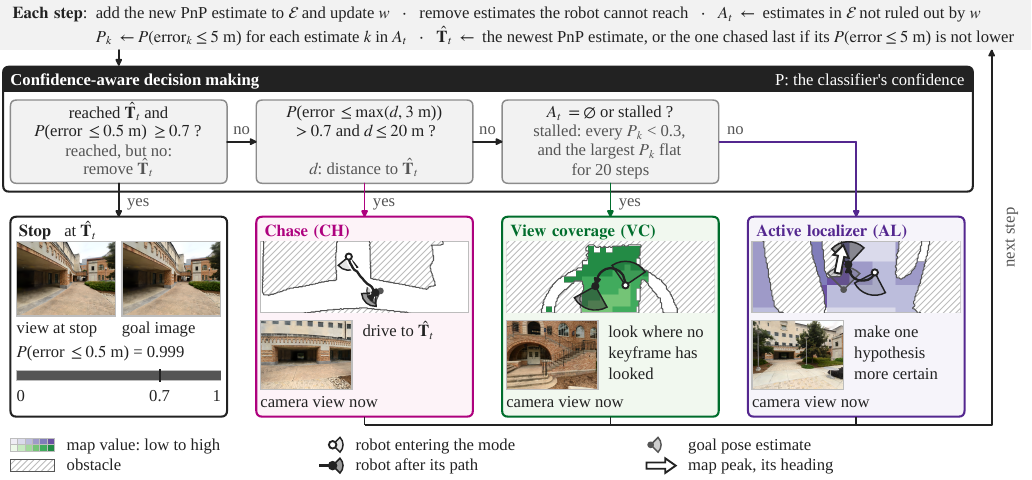}
  \caption{\textbf{At each step, the robot chooses its mode again.}
  The black frame holds the confidence-aware decisions; each reads $P$, the classifier's probability that an estimate's error is within a distance.
  The robot checks them left to right and acts on the first that passes: it stops at $\hat{\mathbf{T}}_t$, chases $\hat{\mathbf{T}}_t$ (CH), or covers views (VC); if none passes, it localizes one hypothesis (AL).
  When it has reached $\hat{\mathbf{T}}_t$ but the stop check fails, it removes $\hat{\mathbf{T}}_t$.
  }
  \label{fig:state-machine}
  \vspace{-4mm}
\end{figure*}

\noindent\textbf{Goal pose hypotheses.}
The robot treats each PnP estimate $\hat{\mathbf{T}}_k$ as a hypothesis of the goal pose, with covariance $\boldsymbol{\Sigma}_k$ and weight $P_k = P(\text{error} \leq 5 \text{m})$.
Nearby estimates are merged into one hypothesis (\cref{app:active-loc}).
Making a hypothesis more certain means finding views that shrink its covariance.

\noindent\textbf{Refinement and Expansion.}
The covariance $\boldsymbol{\Sigma}_k$ comes from the goal corners matched to map points, so a view can shrink it in two ways.
In \emph{refinement}, the view sees goal corners that already have map points, and those points become more certain.
In \emph{expansion}, the view sees goal corners that have no map point yet; SLAM maps them, and they add correspondences.
Expansion needs to know where a goal corner without a map point lies in the scene.
We predict the depth of the goal image with Depth Anything~3~\cite{depthanything3} and, under each hypothesis, place each unmapped goal corner along its pixel ray at that depth.
The depth thus acts as a world model of the goal scene: it predicts what a view would see of goal corners the robot has never mapped, and so changes where the robot looks (\cref{fig:depth-is-helpful}).
This prediction gives the method its name: the depth is the world, a candidate path is the action, and the expected information gain along the path is the reward.

\noindent\textbf{Expected information gain.}
With every goal corner placed, the robot can predict how much a view would help.
For a candidate camera pose $\mathbf{T}$, we predict the covariance $\boldsymbol{\Sigma}_k^{+}(\mathbf{T})$ after a view from $\mathbf{T}$, covering both refinement and expansion.
The expected information gain of the view is the drop in entropy,
\vspace{-3mm}
\begin{equation}
g_{\mathrm{IG},k}(\mathbf{T}) = \tfrac{1}{2}\Bigl(\log\det\boldsymbol{\Sigma}_k - \log\det\boldsymbol{\Sigma}_k^{+}(\mathbf{T})\Bigr).
\label{eq:ig-ent}
\vspace{-2mm}
\end{equation}
A view does not match every goal corner it sees, and matching fails more often far from the viewpoint of the goal image, so each corner's contribution is scaled by the probability that it is matched from $\mathbf{T}$ (\cref{app:match-prob}).

\noindent\textbf{Negative evidence for the goal pose.}
The gain assumes the goal is where the hypothesis puts it, but earlier views may already rule that out.
A keyframe that fails to match the goal image is evidence: had the goal pose been where the keyframe would have seen the goal scene from a similar viewpoint, the match should have succeeded.
For each candidate pose $\mathbf{T}$, we predict whether past keyframes would have matched the goal image if the goal were at $\mathbf{T}$, and lower a weight $w(\mathbf{T}) \in [0.05, 1]$ by the strongest such miss; a later match raises it again (\cref{app:negative-evidence}).
Multiplying the gain by $w$ keeps the robot from seeking views of goal poses that earlier misses have ruled out.
View coverage is built from the same prediction (\cref{method:modes,app:visibility-reuse}).

\noindent\textbf{Which hypothesis to localize.}
With several hypotheses, the robot must also choose which one to localize.
Each hypothesis gets a map $m_k(\mathbf{T}) = P_k\, w(\mathbf{T})\, g_{\mathrm{IG},k}(\mathbf{T})$ over candidate poses.
The robot localizes the hypothesis whose map peaks highest and drives to maximize that map (\cref{eq:J-AL}).
The weight $P_k$ thus decides which hypothesis the robot localizes, and the gain decides where it looks (\cref{app:choose-hypothesis}).

\subsection{Modes of drive}
\label{method:modes}
The robot drives in one of three modes: \emph{view coverage} (VC) looks where no keyframe has looked, \emph{active localizer} (AL) makes one goal pose hypothesis more certain, and \emph{chase} (CH) drives to a goal pose estimate.
The modes share one controller and differ only in the cost that scores a path.

\noindent\textbf{Controller.}
At step $t$, the robot samples candidate paths $\mathcal{T}=\{\mathbf{T}_s,u_s\}_{s=1}^{h}$ over a horizon of $h$ steps, $\mathbf{T}_s$ being the camera pose $s$ steps ahead, with a trajectory-entropy-maximizing sampler~\cite{poyrazoglu2026uncertainty}.
Each path is cut at its first collision with the robot's map, so no cost needs a collision term.
The robot takes the first action of the path
\vspace{-2mm}
\begin{equation}
\mathcal{T}^{\star}=\operatorname*{arg\,min}_{\mathcal{T}} J_M(\mathcal{T}), \qquad M\in\{\mathrm{VC},\,\mathrm{AL},\,\mathrm{CH}\},
\label{eq:mode-argmin}
\vspace{-3mm}
\end{equation}
where $M$ is the mode the state machine picks at step $t$ (\cref{method:state-machine}).
The three costs are in different units, so only one of them scores the paths at a time, and no weight trades them off.

\noindent\textbf{View coverage (VC).}
The robot drives to see what no keyframe has seen yet.
Let $c(\mathbf{T})\in[0,1]$ be the share of the view from pose $\mathbf{T}$ that past keyframes have covered.
It comes from the prediction behind the negative evidence of \cref{method:belief-Exploration}, how much of the view from $\mathbf{T}$ a keyframe has already seen, but every keyframe counts, matched or not, and no later match lowers it (\cref{app:visibility-reuse}). Then
\vspace{-3mm}
\begin{equation}
J_{\mathrm{VC}}(\mathcal{T}) = -\sum_{s=1}^{h}\gamma^{s-1}\bigl(1-c(\mathbf{T}_s)\bigr) - \lambda V_{\mathrm{VC}}(\mathcal{T}),
\label{eq:J-VC}
\end{equation}
where $\gamma<1$ discounts later poses, $V_{\mathrm{VC}}$ is a value-to-go that rewards a path heading toward uncovered views beyond the horizon, and $\lambda>0$ weighs the value-to-go against the sum (\cref{app:modes}).

\noindent\textbf{Active localizer (AL).}
The robot drives to make one goal pose hypothesis $k$ more certain (\cref{method:belief-Exploration}).
It scores a path by the hypothesis map $m_k$:
\vspace{-2mm}
\begin{equation}
J_{\mathrm{AL}}(\mathcal{T}) = -\sum_{s=1}^{h}\gamma^{s-1} m_k(\mathbf{T}_s) - \lambda V_{\mathrm{AL}}(\mathcal{T}),
\label{eq:J-AL}
\vspace{-2mm}
\end{equation}
with $V_{\mathrm{AL}}$ the same value-to-go, read on $m_k$.
The robot does not drive to the hypothesis in this mode; the map decides where it looks.

\noindent\textbf{Chase (CH).}
The robot drives to the goal pose estimate $\hat{\mathbf{T}}$ as fast as it can:
\vspace{-3mm}
\begin{equation}
J_{\mathrm{CH}}(\mathcal{T}) = \min_{s}\, \tau\bigl(\mathbf{T}_s,\hat{\mathbf{T}}\bigr),
\label{eq:J-CH}
\vspace{-2mm}
\end{equation}

where $\tau$ is the time the robot needs to drive from a pose to $\hat{\mathbf{T}}$ around the walls of its map, turns included, within its speed limits (\cref{app:modes}).

\subsection{State machine}
\label{method:state-machine}
At every step, the robot picks its mode again from the goal pose estimates it holds (\cref{fig:state-machine}), since each new keyframe can add, move, or remove an estimate.

\noindent\textbf{Live estimates.}
The robot keeps every PnP estimate it has solved, except those it sets aside: an estimate it has no path to, an estimate whose pose earlier misses rule out ($w$ at its floor), and an estimate that failed the arrival check below.
The remaining estimates form the live set $A_t$, each with its weight $P_k$.

\noindent\textbf{Which estimate to chase.}
The robot considers one estimate $\hat{\mathbf{T}}_t$ for a chase: the newest estimate, unless the estimate chased on the previous step has a weight at least as high, in which case the robot keeps it.
A newer estimate often rests on fewer matches, and should not pull the robot off a better one.
If the kept estimate fails the chase test, the robot considers the newest estimate instead.

\noindent\textbf{Which mode.}
The robot drives in
\vspace{-2mm}
\begin{equation}
M_t =
\begin{cases}
\mathrm{CH} & \text{if } \hat{\mathbf{T}}_t \text{ passes the chase test},\\
\mathrm{VC} & \text{else if } A_t = \emptyset \text{ or stalled},\\
\mathrm{AL} & \text{otherwise}.
\end{cases}
\label{eq:mode}
\vspace{-2mm}
\end{equation}
The chase test (\cref{method:judging-goal-estimates}) takes $d$ as the distance from the robot to $\hat{\mathbf{T}}_t$ and also requires $d \le 20$\,m, where the classifier's error ranges end.
The chase comes first because the robot does not need a certain estimate to make progress.
Before the first estimate, $A_t$ is empty and the robot covers views.
The live set is \emph{stalled} when every $P_k < 0.3$ and the largest $P_k$ has not risen for 20 steps: estimates that stay unlikely and stop improving are likely wrong, so the robot goes back to view coverage.
Otherwise, any live estimate points to where the goal scene may be, which view coverage does not use, so the robot localizes one (AL), and an estimate that is still improving keeps it in AL.

\noindent\textbf{Arrival.}
When the robot's last move passes within a distance $\delta_{\text{pos}}$ and an angle $\delta_{\text{rot}}$ of the estimate it is chasing, it runs the arrival check (\cref{method:judging-goal-estimates}): it stops, or it sets that estimate aside and picks its mode again.
Both tolerances are set smaller than the success thresholds (\cref{sec:setup}).
The evidence behind each decision is in \cref{app:state-machine}.

\begin{table*}[t]
\centering
\scriptsize
\setlength{\tabcolsep}{1.5pt}
\begin{tabular}{Wl{50.0pt}Wl{102.0pt}Wr{20.82pt}Wr{14.82pt}Wr{14.82pt}Wr{14.82pt}Wr{14.82pt}Wr{14.82pt}Wr{20.82pt}Wr{14.82pt}Wr{14.82pt}Wr{14.82pt}Wr{14.82pt}Wr{14.82pt}Wr{20.82pt}Wr{14.82pt}Wr{14.82pt}Wr{14.82pt}Wr{14.82pt}Wr{14.82pt}}
\toprule
 & Method & \multicolumn{6}{c}{Success (\%) $\uparrow$} & \multicolumn{6}{c}{Pace~\cite{mishkin2019benchmarking} (\%) $\uparrow$} & \multicolumn{6}{c}{SPL~\cite{anderson2018evaluation} (\%) $\uparrow$} \\
\cmidrule(l{7.5pt}r){3-8} \cmidrule(l{7.5pt}r){9-14} \cmidrule(l{7.5pt}r){15-20}
 & \multicolumn{1}{r}{Difficulty level} & All & 0 & 1 & 2 & 3 & 4 & All & 0 & 1 & 2 & 3 & 4 & All & 0 & 1 & 2 & 3 & 4 \\
\specialrule{\lightrulewidth}{\aboverulesep}{0pt}
\rowcolor[gray]{0.9} \multicolumn{2}{l}{\textit{Courtyard} (cases)} & 600 & 62 & 76 & 156 & 106 & 200 & 600 & 62 & 76 & 156 & 106 & 200 & 600 & 62 & 76 & 156 & 106 & 200 \\
\addlinespace[1pt]
Baseline & VC + SLING~\cite{wasserman2022lastmile} & 69.3 & 95.2 & 84.2 & 68.6 & 60.4 & 61.0 & 51.0 & 87.5 & 72.3 & 53.7 & 43.8 & 33.4 & 46.3 & \textbf{76.9} & 58.7 & 50.2 & 40.2 & 32.3 \\
\cmidrule(lr){1-20}
Ours (\OurMethod) & VC + AL + CH (confidence-aware) & \textbf{84.3} & \textbf{100} & \underline{94.7} & \textbf{90.4} & \underline{72.6} & \textbf{77.0} & \textbf{62.0} & 88.2 & 80.5 & \textbf{71.5} & \underline{52.0} & \textbf{44.8} & \textbf{53.2} & 66.2 & \underline{62.7} & \textbf{60.5} & \underline{45.0} & \textbf{44.2} \\
Ablations & VC\phantom{ + AL} + CH (confidence-aware) & 74.3 & \underline{98.4} & 90.8 & 77.6 & 67.0 & 62.0 & 54.8 & \textbf{88.8} & 76.8 & 61.1 & 47.3 & 34.9 & 46.4 & \underline{67.4} & 59.9 & 52.8 & 40.8 & 32.8 \\
 & VC + AL + CH (only when sure) & \underline{82.0} & \underline{98.4} & \underline{94.7} & \underline{87.2} & \textbf{79.2} & \underline{69.5} & \underline{60.9} & \underline{88.5} & \underline{81.3} & \underline{69.6} & \textbf{54.8} & \underline{41.1} & \underline{49.7} & 63.3 & 58.8 & 55.7 & \textbf{46.2} & \underline{39.3} \\
 & VC\phantom{ + AL} + CH (only when sure) & 66.0 & 93.5 & 85.5 & 66.0 & 56.6 & 55.0 & 45.2 & 81.1 & 70.3 & 50.4 & 35.3 & 25.7 & 33.5 & 46.3 & 47.8 & 37.8 & 28.3 & 23.5 \\
 & VC\phantom{ + AL} + CH (no classifier) & 73.2 & \underline{98.4} & \textbf{96.1} & 84.6 & 70.8 & 49.0 & 55.3 & 87.9 & \textbf{82.4} & 68.3 & 50.1 & 27.6 & 47.0 & 67.3 & \textbf{64.5} & \underline{58.6} & 43.9 & 26.8 \\
\addlinespace[3pt]
\rowcolor[gray]{0.9} \multicolumn{2}{l}{\textit{Cathedral} (cases)} & 600 & 38 & 76 & 159 & 109 & 218 & 600 & 38 & 76 & 159 & 109 & 218 & 600 & 38 & 76 & 159 & 109 & 218 \\
\addlinespace[1pt]
Baseline & VC + SLING~\cite{wasserman2022lastmile} & 61.0 & 89.5 & 80.3 & 64.8 & 65.1 & 44.5 & 44.9 & 80.3 & 63.6 & 49.5 & 46.3 & 28.2 & 43.6 & \underline{68.7} & 51.7 & 49.5 & 46.3 & 30.6 \\
\cmidrule(lr){1-20}
Ours (\OurMethod) & VC + AL + CH (confidence-aware) & \underline{77.7} & \textbf{100} & 88.2 & \underline{83.6} & \textbf{82.6} & \underline{63.3} & \underline{56.6} & 85.7 & 74.5 & \underline{62.8} & \textbf{58.5} & \underline{39.7} & \textbf{54.5} & 68.3 & \underline{62.8} & \underline{61.3} & \textbf{56.4} & \textbf{43.4} \\
Ablations & VC\phantom{ + AL} + CH (confidence-aware) & 72.5 & \underline{97.4} & 88.2 & 78.6 & 75.2 & 56.9 & 51.4 & 87.0 & 74.5 & 57.8 & 48.4 & 34.1 & 49.0 & 67.3 & 61.4 & 55.1 & 48.6 & 37.3 \\
 & VC + AL + CH (only when sure) & \textbf{78.0} & \textbf{100} & \underline{90.8} & \textbf{86.2} & \underline{76.1} & \textbf{64.7} & \textbf{56.9} & \underline{89.4} & \underline{76.4} & \textbf{64.1} & \underline{54.2} & \textbf{40.6} & \underline{52.2} & 66.8 & 59.3 & 59.5 & 50.2 & \underline{42.8} \\
 & VC\phantom{ + AL} + CH (only when sure) & 57.0 & 94.7 & 75.0 & 59.1 & 54.1 & 44.0 & 40.3 & 82.1 & 62.7 & 41.5 & 36.8 & 26.3 & 34.1 & 49.6 & 45.8 & 35.0 & 33.0 & 27.3 \\
 & VC\phantom{ + AL} + CH (no classifier) & 76.0 & \textbf{100} & \textbf{97.4} & 82.4 & 74.3 & 60.6 & 56.4 & \textbf{90.4} & \textbf{82.4} & \underline{62.8} & 54.1 & 38.0 & \textbf{54.5} & \textbf{71.7} & \textbf{68.2} & \textbf{61.6} & \underline{53.2} & 42.2 \\
\bottomrule
\end{tabular}
\caption{\textbf{Results on Courtyard and Cathedral Scenes.}
Methods are written as the modes they use: view coverage (VC), active localizer (AL) and chase (CH), with the rule that starts a chase in parentheses.
Gray rows: the scene and its number of test cases in each column.
Bold: best in a column of a scene; underlined: second best.
}
\label{tab:main-results}
\vspace{-3mm}
\end{table*}

\vspace{-2mm}
\section{Experiments}
\label{sec:experiments}
\providecommand{\tbd}{\textcolor{red}{xx}}
We compare \OurMethod with the baselines end to end (\cref{sec:main-results}).
We test its two parts: goal localization (\cref{sec:robust}) and the classifier, which judges goal estimates, decides when to chase them and rejects wrong goals (\cref{sec:pc_results}).

\subsection{Setup}
\label{sec:setup}
\begin{figure*}[t]
\centering
\includegraphics[width=\linewidth]{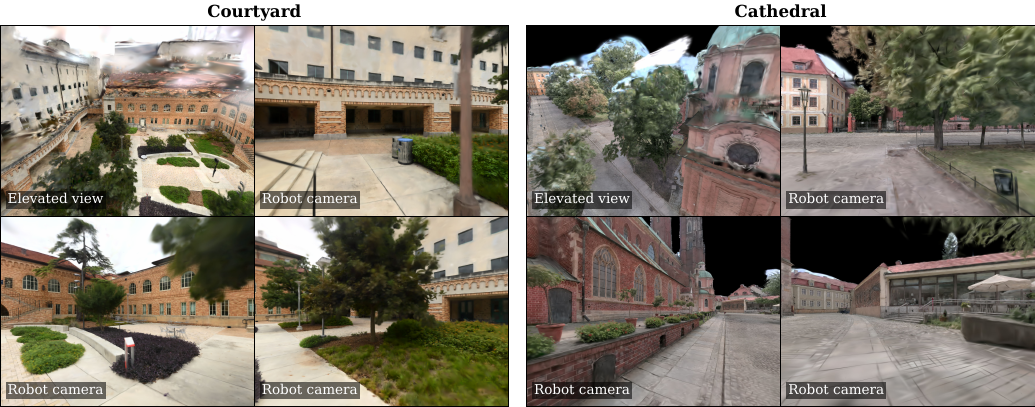}
\caption{\textbf{The two 3D Gaussian Splatting reconstructions, a courtyard and a cathedral.}
In each scene, the top left view is 12\,m above and 10\,m behind the start pose nearest the center of the scene's start and goal positions.
The other three views are the robot's camera at the start poses nearest the centers of the three thirds of the 2nd to 98th percentile range of the start and goal positions, along the direction in which they spread most.}
\label{fig:courtyard_GS}
\end{figure*}

\noindent\textbf{Scenes and cases.}
We build 600 start--goal pairs in each of two 3D Gaussian Splatting (GS) reconstructions, a courtyard and a cathedral (\cref{fig:courtyard_GS}).
Every pair is connected by a collision-free path, and the start image shows at least 20\% of the landmarks of the goal image.
We rate the difficulty from 0 to 4: up to two points for the length of the shortest path (under 6\,m: 0, 6--12\,m: 1, 12\,m or more: 2) and up to two for the change of viewpoint, the median angle between the start and goal viewing rays to their shared landmarks (under 15\textdegree: 0, 15--50\textdegree: 1, 50\textdegree{} or more: 2). We sample more cases with difficulty 4 to test long-range visual servoing.

\noindent\textbf{Robot.}
In simulation, the robot is an Ackermann-steering vehicle with a 0.1\,m disc as its body.
It estimates its own pose with stereo ORB-SLAM3~\cite{campos2021orbslam3} and has \StepBudget{} steps; each step (0.2\,s) is one action.

\noindent\textbf{Methods.}
Note that we are not comparing exploration policies, therefore, our only method of comparison is SLING~\cite{wasserman2022lastmile}.
We provide variants of our methods as comparable baselines. 
The baselines explore with our view coverage (VC) mode until their own rule hands over to their own policy.
\emph{VC + SLING} hands over to the last mile of SLING~\cite{wasserman2022lastmile} when one view has at least 50 matches.
For every method, the arrivals are when a robot is within $\delta_{\text{pos}} = 0.2$\,m and $\delta_{\text{rot}} = 6$\textdegree{} of the goal estimate.

\noindent\textbf{Metrics.}
A drive succeeds when the robot stops within 0.5\,m and 15\textdegree{} of the goal within \StepBudget{} steps.
Pace~\cite{mishkin2019benchmarking} scores a successful drive by the share of the \StepBudget{} steps left when it ends, and SPL by the shortest path over the longer of that path and the distance driven.

\subsection{Navigation performance}
\label{sec:main-results}
\OurMethod succeeds in 84.3\% of the Courtyard drives (+15.0\,pp vs.\ SLING) and 77.7\% of the Cathedral drives (+16.7\,pp; \cref{tab:main-results}).
At difficulty 0, \OurMethod has a Pace of 88.2 on Courtyard (+0.7\,pp vs.\ SLING) and 85.7 on Cathedral (+5.4\,pp), and an SPL of 66.2 on Courtyard ($-$10.7\,pp).
In the long-range, large-parallax cases that \OurMethod targets (difficulty 4), \OurMethod succeeds in 77.0\% of the Courtyard drives (+16.0\,pp vs.\ SLING) and 63.3\% of the Cathedral drives (+18.8\,pp), and leads in Pace and SPL by 11.4 to 12.8\,pp in both scenes.

\begin{figure}[t]
  \centering
  \includegraphics[width=\columnwidth]{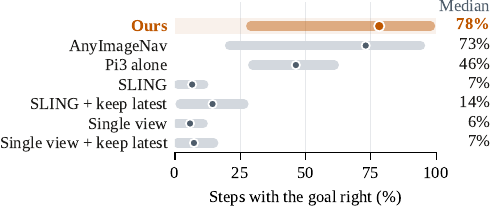}
  \caption{\textbf{Ours keeps a right goal estimate on the most steps.}
  Share of steps with an estimate within 0.25\,m and 5\textdegree{} of the goal pose, one score per drive (300 drives).
  Dot and number: median. Bar: 95\% confidence interval.}
  \label{fig:robust-score}
  \vspace{-3mm}
\end{figure}

\begin{figure}[t]
  \centering
  \includegraphics[width=\columnwidth]{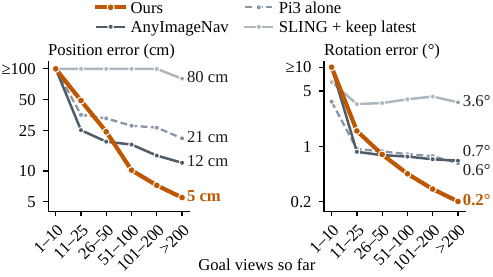}
  \caption{\textbf{Our goal estimate keeps improving with more goal views.}
  Median error at each step, grouped by the number of goal views so far (images that see at least 20\% of the goal's map points).
  After more than 200 goal views, ours is at 5\,cm and 0.2\textdegree{}, the others at 12\,cm and 0.6\textdegree{} or more.}
  \label{fig:robust-views}
  \vspace{-3mm}
\end{figure}

\subsection{Goal estimation performance}
\label{sec:robust}
We test how robust the goal estimate is out of view and how accurate the goal estimate can become.
In 300 replayed Courtyard drives, the robot explores for 500 steps without steering to the goal.
For robustness, ours is right (within 0.25\,m and 5\textdegree) on 78\% of the steps in the median drive, the most of all estimators (\cref{fig:robust-score}).
Single-view estimators such as SLING lose the goal once the goal leaves the view, even when keeping the latest estimate.
For accuracy, our error keeps falling as goal views accumulate, to 5\,cm and 0.2\textdegree, while AnyImageNav~\cite{deng2026anyimagenav} levels off at 12\,cm and 0.7\textdegree{} (\cref{fig:robust-views}).
Only with 11--50 goal views is AnyImageNav more accurate, as Pi3 relates views across larger viewpoint changes.
Registering the goal image incrementally, as in SfM, therefore solves the out-of-view problem and runs on any keyframe-based SLAM already on the robot.

\subsection{Classifier performance}
\label{sec:pc_results}
\begin{figure}[t]
  \centering
  \includegraphics[width=\columnwidth]{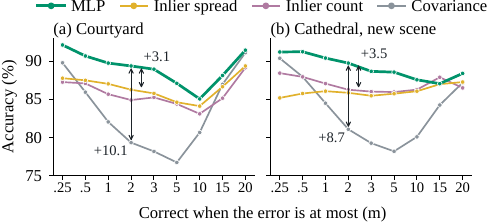}
  \caption{\textbf{Accuracy against the threshold $\alpha$:} an estimate is correct when its goal-camera position error is at most $\alpha$.
  (a) Courtyard, (b) Cathedral, a new scene. Arrows at $\alpha = 2$\,m: the lead of the MLP over the covariance and over the best single cue.}
  \label{fig:pc_accuracy}
  \vspace{-3mm}
\end{figure}

\begin{figure}[t]
  \centering
  \includegraphics[width=0.85\columnwidth]{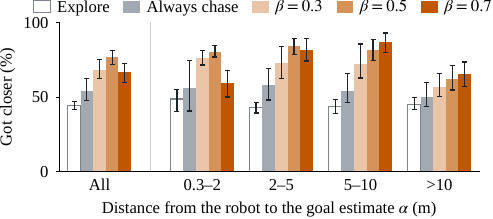}
  \caption{\textbf{Chase steps that the test allows move the robot toward the goal more often.}
  Share of steps whose motion shortens the robot's geodesic distance to the goal, by the robot's distance $\alpha$ to the estimate.
  Always chase: every estimate is chased. Explore: steps that explore with an estimate in hand.
  Whiskers: 95\% bootstrap intervals over Courtyard cases.}
  \label{fig:chase_distance}
  \vspace{-3mm}
\end{figure}

We test the classifier in its three roles: judging a goal estimate, deciding when to chase, and checking an arrival.
Trained on Courtyard, the classifier judges 89.4\% of new Courtyard estimates and 89.7\% of estimates on the unseen Cathedral correctly at $\alpha = 2$\,m, 10.1 and 8.7\,pp more than the covariance (\cref{fig:pc_accuracy}).
When the classifier allows a chase, 67 to 77\% of the chase steps bring the robot closer to the goal, vs.\ 54\% when the robot chases every estimate (\cref{fig:chase_distance}).
At arrival, the check cuts wrong stops from 14.1\% to 0.9\% of the drives on Courtyard and from 11.2\% to 0.4\% on Cathedral, while rejecting almost no right goal (\cref{tab:rejection}).
The predicted goal error therefore judges goal estimates better than the covariance, lets the robot chase before an estimate is exact, and keeps the robot from stopping at a wrong goal.

\begin{table}[t]
\centering
\footnotesize
\setlength{\tabcolsep}{3pt}
\begin{tabular*}{\columnwidth}{@{\extracolsep{\fill}}lrrrr@{}}
\toprule
 & \multicolumn{2}{c}{Courtyard} & \multicolumn{2}{c}{Cathedral} \\
\cmidrule(lr){2-3}\cmidrule(l){4-5}
 & No check & Check & No check & Check \\
\midrule
Success (\%) $\uparrow$ & 79.4 & \textbf{86.3} & 78.2 & \textbf{82.1} \\
Wrong stops (\%) $\downarrow$ & 14.1 & \textbf{0.9} & 11.2 & \textbf{0.4} \\
Wrong goals rejected $\uparrow$ & 0/126 & \textbf{145/150} & 0/101 & \textbf{133/137} \\
Right goals rejected $\downarrow$ & 0/707 & 3/777 & 0/699 & 1/736 \\
\bottomrule
\end{tabular*}
\caption{\textbf{The arrival check rejects almost every wrong goal and almost no right one.}
Cases 1--300 of each scene, three drives per case. Rejected: rejected arrivals over arrivals at such estimates.
In these runs, the check stops only if $P(e \le 0.25\,\text{m}) \ge 0.7$ (\cref{tab:stop-check-full}).}
\label{tab:rejection}
  \vspace{-3mm}
\end{table}

\subsection{Ablation study}
\label{sec:ablation}
We ablate the active localizer (AL) and confidence-aware chasing (\cref{tab:main-results}).

\noindent\textbf{Effect of AL.}
AL raises success by 10.0\,pp (74.3$\rightarrow$84.3, Courtyard) and 5.2\,pp (72.5$\rightarrow$77.7, Cathedral) with confidence-aware chasing, and by 16.0\,pp (66.0$\rightarrow$82.0, Courtyard) and 21.0\,pp (57.0$\rightarrow$78.0, Cathedral) with chasing only when sure.

\noindent\textbf{Effect of confidence-aware chasing.}
Without AL, confidence-aware chasing outperforms chasing only when sure by 8.3\,pp (66.0$\rightarrow$74.3, Courtyard) and 15.5\,pp (57.0$\rightarrow$72.5, Cathedral).
Even chasing every estimate without the classifier outperforms chasing only when sure, by 7.2\,pp (66.0$\rightarrow$73.2, Courtyard) and 19.0\,pp (57.0$\rightarrow$76.0, Cathedral), since driving toward an estimate yields new goal views that refine the estimate (\cref{sec:robust}).
With AL, the chase rule changes success little (82.0$\rightarrow$84.3, Courtyard; 78.0$\rightarrow$77.7, Cathedral).
AL and chasing often follow similar paths, as the information gain on the goal pose peaks near the goal pose estimate, so the ablation cannot fully separate the gain of AL from the gain of early chasing.
AL thus gives the largest gain, and chasing early outperforms waiting for a sure estimate.

\subsection{Real-world experiment}

We compare \OurMethod with SLING~\cite{wasserman2022lastmile} in a courtyard and an indoor environment, with five trials per method in each scene.
Experiments use a \arxivor{1/5-scale car-like robot built on AlphaTruck~\cite{rana2026alphatruck}}{custom-built 1/5-scale car-like robot} with the full pipeline running onboard.

\begin{figure}
    \centering
    \includegraphics[width=\linewidth]{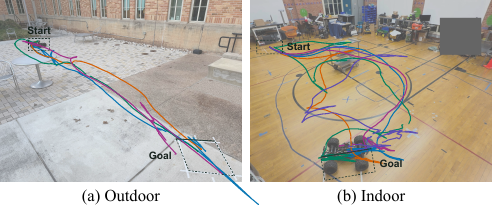}
    \caption{\textbf{Real-world Experiments.}
Successful \OurMethod trajectories in (a) the courtyard to test sim2real transfer and (b) a laboratory to test generalization to new scenes. Colors distinguish runs; dashed boxes mark the start and goal regions.}
    \label{fig:real-experiment-figure}
    \vspace{-3mm}
\end{figure}

\Cref{fig:real-experiment-figure} shows the environments and recorded trajectories.
Both methods achieve the same success rate, while \OurMethod has lower average completion time and path length in both scenes (\cref{tab:realworld-mean-median}).
Physical platform details and onboard timings of each component are provided in \cref{app:compute}.

\vspace{-2mm}

\begin{table}[t]
\centering
\footnotesize
\setlength{\tabcolsep}{3pt}
\begin{tabular*}{\columnwidth}{@{\extracolsep{\fill}}lrrrr@{}}
\toprule
 & \multicolumn{2}{c}{Outdoor} & \multicolumn{2}{c}{Indoor} \\
\cmidrule(lr){2-3}\cmidrule(l){4-5}
 & SLING & Ours & SLING & Ours \\
\midrule
Success $\uparrow$ & 4/5 & 4/5 & 5/5 & 5/5 \\
Time (s) $\downarrow$ & 69.8/68.2 & \textbf{64.5/60.1} & 70.2/60.8 & \textbf{59.2/52.0} \\
Path (m) $\downarrow$ & 28.0/28.1 & \textbf{26.4/25.0} & 33.1/30.5 & \textbf{23.8/20.7} \\
\bottomrule
\end{tabular*}
\caption{\textbf{Real-world navigation.} Time and SLAM-estimated path entries show \emph{mean/median} over successful runs.}
\label{tab:realworld-mean-median}
\vspace{-3mm}
\end{table}

\section{Conclusion}
We presented \OurMethod visual servoing method for car-like robots operating in unknown and complex environments. The distinguishing features of \OurMethod are: it reasons about the quality of the estimate considering both image feature diversity and the covariance of the goal-pose estimate; when the estimate is not good, it switches to an exploration pattern to improve it. Once it is confident about the estimate, it starts chasing the goal using a long-horizon model predictive controller. To implement the controller, \OurMethod uses a World Model based on depth prediction to predict information gain across the trajectory. 

We evaluate \OurMethod in two scenes. The first is based on data we collected and the second acts as a test environment.
\OurMethod improves success rate over SLING~\cite{wasserman2022lastmile} by 15.0 and 16.7 percentage points, respectively.

We also perform real-world experiments on a 1/5-scale car-like robot, with the full pipeline running onboard. 
\OurMethod reduces mean completion time relative to SLING by 7.6\% outdoors and 15.7\% indoors, and mean SLAM-estimated path length by 5.5\% and 28.2\%, respectively.

\noindent\textbf{Limitations.}
In the current implementation, the world model is based on depth-prediction, gaussian splatting and re-projection. In the future, we would like to incorporate additional learned components such as depth inpainting. Another interesting line of work is to incorporate semantic features beyond  ORB-features used in our SLAM-module.

\newpage
\iftoggle{cvprfinal}{\section*{Acknowledgment}
This work was supported in part by the National Science Foundation Awards NSF \#2548960 and \#2504906 and National Research Foundation of Korea (NRF) grant No. RS-2024-00462874. We thank Andrii Shramko for sharing the 3D Gaussian Splatting capture of Wroc{\l}aw Cathedral from which the Cathedral scene is built, and for permission to use and redistribute it.}{}
{
    \small
    \bibliographystyle{ieeenat_fullname}
    \bibliography{main}
}

\arxivor{}{\clearpage}%

\clearpage
\arxivor{}{\setcounter{page}{1}}%
\arxivor{\newpage\twocolumn[\centering\Large\textbf{\thetitle}\\\vspace{0.5em}Appendix\\\vspace{1.0em}]}{\maketitlesupplementary}%
\nocite{bayes_search_2006,hahn2021nrns,mos3d_2021,negative_info_2006,wang2025pi3,wang2025vggt,williams2017mppi,xia2018gibson}%
\makeatletter\newcommand{\citeS}[1]{\arxivor{\cite{#1}}{{\@fileswfalse\cite{#1}}}}\makeatother%

\iftoggle{cvprfinal}{}{}
\section{Code and data release}
\label{app:release}
We will release the code and the data of this paper as open source.

\providecommand{\pinfloat}[2]{\iftoggle{cvprfinal}{}{\setcounter{#1}{#2}}}
\section{Gaussian Splat Scenes}
\label{app:GS-scenes}

\subsection{Dataset}
\label{app:dataset}
We draw start and goal poses at random in the free space of each scene, 1.5 to 30\,m apart in a straight line.
A pair is kept only if at least 10 landmarks of the goal view, and at least 20\% of them, lie inside the start view with a clear line of sight on the 2-D obstacle map.
We require this view overlap because our task is visual servoing, not image-goal navigation.
Image-goal navigation also asks how to explore better, which is not a focus of this paper.
A kept pair must also be reachable, so a hybrid A* planner must find a collision-free path between its two poses on the scene's true map.
The start and goal poses are checked for collisions with a 0.80$\times$0.55\,m body, larger than the 0.1\,m disc that the simulated robot uses.
Last, a pair is dropped when its start and its goal both lie within 0.5\,m of the start and the goal of a pair already kept.

We rate each pair by two scores, each at one of three levels (0, 1 and 2).
The first score is for the length of the shortest path, that of a point between the start and goal positions through the free cells of the obstacle map (under 6\,m: 0, 6--12\,m: 1, 12\,m or more: 2).
The second score is for the change of viewpoint, the median angle between the start and goal viewing rays to their shared landmarks (under 15\textdegree: 0, 15--50\textdegree: 1, 50\textdegree{} or more: 2).
The difficulty of a pair is the sum of its two scores, from 0 to 4 (\cref{sec:setup}).

The 600 pairs of a scene are its cases 1--600.
Cases 1--300 are kept as drawn.
We then added cases 301--400, kept only if their difficulty is 2 or more, cases 401--500, kept only if it is 4, and cases 501--600, which fill the combinations of the two scores that cases 1--500 cover least.

We set the cuts between the levels at round values near the values that split Courtyard cases 1--300 into thirds, 5.7 and 11.5\,m for the shortest path and 14\textdegree{} and 51\textdegree{} for the change of viewpoint.
With these cuts, 111, 95 and 94 of these 300 cases score 0, 1 and 2 for the shortest path, and 109, 90 and 101 for the change of viewpoint.
Cathedral uses the same cuts.
Its longer paths give 43, 67 and 190 of its cases 1--300 a score of 0, 1 and 2 for the shortest path, against 112, 88 and 100 for the change of viewpoint.

\subsection{Scenes and start--goal pairs}
\label{app:scenes}
\begin{figure*}[t]
  \centering
  \includegraphics[width=\textwidth]{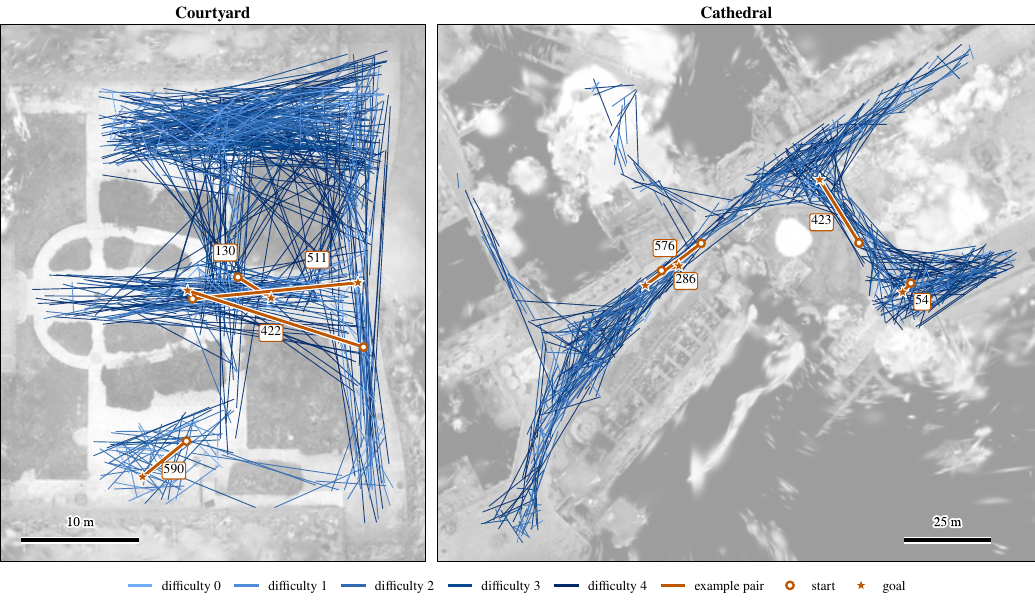}
  \caption{\textbf{At difficulty 0 the start lies within 6\,m of the goal, and at difficulty 4 up to 30\,m away.}
  Each line joins the start and the goal of one pair on an orthographic top-down render of the scene, darker for a higher difficulty.
  The orange lines are four pairs per scene, one from each corner of the difficulty grid, with the start as a circle and the goal as a star.}
  \label{fig:pairs-map}
\end{figure*}

\cref{fig:pairs-map} draws the 600 start--goal pairs of each scene on a top-down view of the scene.

\begin{figure*}[t]
  \centering
  \includegraphics[width=\textwidth]{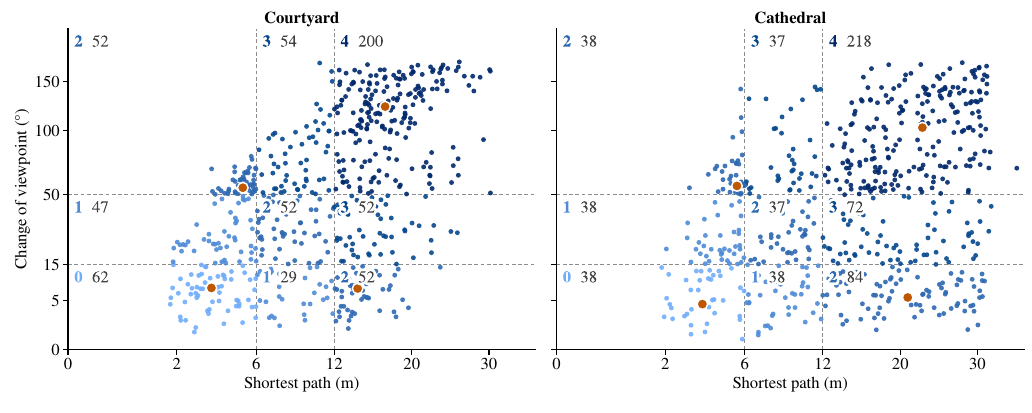}
  \caption{\textbf{The 600 pairs of each scene cover all nine cells of the difficulty grid.}
  Each dot is one pair, placed by its shortest path and its change of viewpoint, darker for a higher difficulty.
  The dashed lines are the cuts of the two scores, at 6 and 12\,m and at 15$^\circ$ and 50$^\circ$.
  In each cell, the bold number is the difficulty and the gray number is the count of pairs.
  Both axes have a square-root scale.
  The orange dots are the four pairs per scene of \cref{fig:pairs-map}.}
  \label{fig:pairs-scatter}
\end{figure*}

The two scores of a pair (\cref{app:dataset}) form a grid of nine cells.
\cref{fig:pairs-scatter} places every pair in the grid.

\section{Simulator}
\label{app:simulator}
The simulator renders the camera images from the 3D Gaussian Splatting scene and moves the robot with a kinematic car model.
The scene itself is only rendered.
Collisions and the robot's obstacle sensing use a 2-D obstacle map of the scene.

\subsection{Obstacle map and collisions}
\label{app:sim-map}
Each scene has one 2-D obstacle map with 0.05\,m cells, which we call the true map.
It covers 48.0 by 46.4\,m in Courtyard and 203.0 by 179.8\,m in Cathedral.
The true map of Courtyard comes from a LiDAR scan of the real courtyard, placed in the reconstruction by hand.
No scan exists for Cathedral, so its true map is computed from the reconstruction.
A cell is an obstacle when at least two Gaussian centers lie 0.2 to 2.0\,m above the local ground, and the result was then corrected by hand.
The simulated robot's body is a disc of 0.1\,m radius centered on the rear axle.
At every step the simulator tests this disc along the whole motion of the step against the obstacle cells of the true map.
A collision ends the drive as a failure, so the robot cannot slide along an obstacle.
The true map is also used to compute the shortest paths and the line-of-sight tests of \cref{app:dataset}.

\subsection{Simulated LiDAR}
\label{app:sim-lidar}
The robot does not use the true map.
It senses obstacles with a simulated 2-D LiDAR and builds its own map from the readings (\cref{app:modes}).
At every step, 1{,}604 rays leave the robot's true position over $360^{\circ}$ and run through the true map for up to 10\,m.
A ray stops at the first obstacle cell, so the robot sees only the obstacles in its line of sight and nothing behind them.
The readings have no noise.
They are written into the robot's map at the pose that visual SLAM reports, so an error of that pose shifts the map, and nothing is written while visual SLAM has lost track.
The robot's map has 0.05\,m cells, and a cell that no ray has reached counts as free.

\subsection{Robot model}
\label{app:sim-robot}
The robot is a car-like vehicle with a kinematic bicycle model, and its state is the pose of the rear axle.
The wheelbase is 0.5\,m and the steering angle is limited to $\pm 0.5$\,rad ($28.6^{\circ}$), which gives a tightest turn of 0.92\,m at the rear axle.
The speed is limited to $\pm 2.5$\,m/s, so the robot can reverse, and the acceleration to 4\,m/s$^{2}$.
The steering angle has no rate limit.
One step holds one speed and one steering angle for 0.2\,s, and the motion has no noise.
The stereo camera sits above the rear axle and points straight ahead, without pitch or roll.
The scenes have no collision mesh, so the robot does not follow the ground, and the camera stays at one constant height in each scene, about 1.8\,m above the ground in Courtyard and about 1.7\,m in Cathedral.
Where the ground is not level, as in Cathedral, whose ground has a slight slope, the height of the camera above the ground therefore changes along a drive.
Each image has $640 \times 480$ pixels and a $90^{\circ}$ horizontal field of view, and the stereo baseline is 0.12\,m.
Within one step the simulator renders ten stereo pairs along the motion, one every 0.02\,s, and visual SLAM uses all of them.
The images have no sensor noise, exposure change or motion blur.
The real robot of \cref{app:platform} has other dimensions and limits.

\section{Real robot}
\label{app:real-robot}
This section describes the robot of the real-world experiments (\cref{tab:realworld-mean-median}) and what its onboard computer does in a drive.

\subsection{System Specification}
\label{app:platform}
\begin{figure}[t]
  \centering
  \includegraphics[width=\columnwidth]{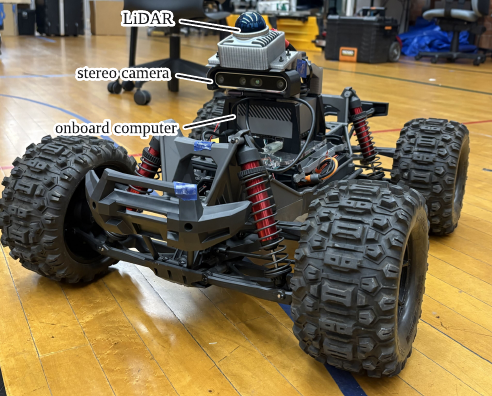}
  \caption{\textbf{The robot of the real-world experiments.}
  A 1/5 scale car-like robot. The LiDAR sits above the stereo camera, and the onboard computer is below them.}
  \label{fig:robot}
\end{figure}

Real experiment used \arxivor{AlphaTruck~\cite{rana2026alphatruck}, a 1/5 scale Ackermann mobile robot platform}{a 1/5 scale custom Ackermann mobile robot platform} (\cref{fig:robot}) with NVIDIA Jetson AGX Orin for onboard computation. 
The system has a RealSense D455 camera and Livox Mid-360 LiDAR as the main sensors. Our method does not rely on additional sensors such as an IMU.
The robot has a wheelbase of 0.48\,m and a largest steering angle of $23^{\circ}$, which gives a tightest turn of 1.13\,m at the rear axle.
In the real-world drives of \cref{tab:realworld-mean-median}, the controller keeps the speed within $\pm 1.0$\,m/s, the acceleration within 1.0\,m/s$^{2}$ and the steering rate within 1.0\,rad/s.
The planner models the body as a rectangle of 0.80 by 0.55\,m and keeps 0.10\,m of clearance to obstacles.
The method uses only the left and right infrared images of the camera, at $640 \times 360$ pixels and 30\,Hz with the infrared projector off, and ORB-SLAM3~\cite{campos2021orbslam3} runs on them in stereo mode, without an IMU.
The two imagers are 0.095\,m apart, and the camera sits about 0.28\,m above the ground.
The LiDAR is used only for the obstacle map.
Its returns between 0.13 and 1.18\,m above the ground mark obstacles in a 12.1\,m square grid around the robot with 0.10\,m cells, which the method collects into its own map of 40 by 40\,m.

\subsection{Onboard computation}
\label{app:compute}
\Cref{app:platform} describes the robot.
Everything runs on an NVIDIA Jetson AGX Orin in its MAXN power mode, and the robot uses no off-board computer.
\Cref{tab:compute} lists what this computer does in a drive, averaged over the ten \OurMethod{} drives of \cref{tab:realworld-mean-median}.
A drive is timed from its first plan to its last and lasts 86.3\,s on average, the unsuccessful drive included.
The logs time three workers that run in parallel during a drive, the tracking thread of visual SLAM, the goal estimation thread and the planner process.
Each of them does one step at a time, so the steps of one worker do not overlap, and their times add up to the time that the worker is busy.
All times are wall-clock times.
The workers share the processor cores and one GPU, so the times of different workers do not add up to the length of the drive, and each time includes the slowdown that the other workers cause.
The tracking thread is busy for 84.7 of the 86.3\,s.
Goal estimation is busy for 52.9\,s, most of it in the pose solve.
The planner is busy for 71.5\,s and finishes 1.4 plans per second.
A plan takes longest in AL, where the planner predicts the information gain of each candidate path.
The depth of the goal image is predicted once per goal image, before the drive.
The logs do not time the other processes, among them the local mapping, loop closing and map-point covariance threads of ORB-SLAM3, the LiDAR costmap node, which updates the costmap at 9.8\,Hz, and the command loop, which sends the vehicle a command at 20\,Hz.
Over the same drives the CPU is 41\% busy and 7.7\,GB of memory is in use (medians of once-per-second samples).

\pinfloat{table}{4}%
\begin{table*}[t]
\centering
\small
\setlength{\tabcolsep}{4pt}
\begin{tabular}{@{}lrrrr@{}}
\toprule
Step & Calls & Median per call & p95 per call & Time \\
\midrule
\multicolumn{5}{@{}l}{\textit{Tracking thread of visual SLAM, busy for 84.7\,s}} \\
\quad Stereo tracking of a camera frame (ORB-SLAM3) & 1{,}853 & 28\,ms & 37\,ms & 53.5\,s \\
\quad Rest of the loop (image conversion, keyframe hand-off, status message) & 1{,}853 & 11\,ms & 50\,ms & 31.2\,s \\
\addlinespace
\multicolumn{5}{@{}l}{\textit{Goal estimation thread, busy for 52.9\,s}} \\
\quad Matching new keyframes to the goal image (TinyRoMa) & 70 & 45\,ms & 181\,ms & 4.6\,s \\
\quad Goal pose solve (PnP-RANSAC, refinement, re-check of the kept estimates) & 155 & 146\,ms & 688\,ms & 32.7\,s \\
\quad Rest of a goal update (collecting, covariance, message to the planner) & 155 & 59\,ms & 344\,ms & 15.7\,s \\
\addlinespace
\multicolumn{5}{@{}l}{\textit{Planner process, busy for 71.5\,s}} \\
\quad Plan in VC & 34 & 374\,ms & 905\,ms & 14.5\,s \\
\quad Plan in AL & 17 & 699\,ms & 1{,}634\,ms & 13.5\,s \\
\quad Plan in CH & 68 & 432\,ms & 1{,}089\,ms & 36.3\,s \\
\quad Plan that finds no collision-free path & 1 & 345\,ms & 737\,ms & 0.3\,s \\
\quad Rest of a plan request (reading the request, logging) & 121 & 32\,ms & 169\,ms & 6.9\,s \\
\addlinespace
\multicolumn{5}{@{}l}{\textit{Before the drive, once per goal image}} \\
\quad Depth prediction of the goal image (Depth Anything 3) & 1 & 11.6\,s & 15.0\,s (max) & 11.6\,s \\
\bottomrule
\end{tabular}
\caption{\textbf{Wall-clock time of the three timed workers on the Jetson AGX Orin, averaged over the ten \OurMethod{} drives of \cref{tab:realworld-mean-median}.} The workers run in parallel, and each does one step at a time. The steps of one worker therefore do not overlap, and their times add up to the time that the worker is busy. Calls and Time are averages per drive.}
\label{tab:compute}
\end{table*}

\section{Failure reason analysis}
\label{app:failure-reasons}
\Cref{tab:failure-reasons} sorts every failed \OurMethod{} drive of \cref{tab:main-results} by what happened to its goal estimate and by how the drive ended.
A goal estimate is right when it is within 0.5\,m and 15\textdegree{} of the goal.
The rows are mutually exclusive and cover every failed drive, so each failed drive is counted in exactly one of 1a, 1b, 2a and 2b.
Most failed drives never had a right goal estimate, 85 of 94 on Courtyard and 122 of 134 on Cathedral.
Most of these ran out of steps, and 17 on Courtyard and 2 on Cathedral ended with a stop at a wrong estimate.
In the remaining 9 and 12 failed drives, goal estimation reported a right estimate at some step.
At the final step it reported a right estimate in 5 and 9 of them (row 2a) and a wrong one in 4 and 3 (row 2b).

\begin{table}[t]
\centering
\footnotesize
\setlength{\tabcolsep}{3pt}
\begin{tabular*}{\columnwidth}{@{\extracolsep{\fill}}lrrrr@{}}
\toprule
Goal estimate & All & Wrong stop & Collision & Time out \\
\midrule
\multicolumn{5}{@{}l}{\textit{Courtyard}} \\
\hspace{0.4em}All failed drives & 94 & 18 & 0 & 76 \\
\hspace{0.4em}1\enspace Never had a right estimate & 85 & 17 & 0 & 68 \\
\hspace{1.2em}1a\enspace No estimate at any step & 0 & 0 & 0 & 0 \\
\hspace{1.2em}1b\enspace Only wrong estimates & 85 & 17 & 0 & 68 \\
\hspace{0.4em}2\enspace Had a right estimate & 9 & 1 & 0 & 8 \\
\hspace{1.2em}2a\enspace Last estimate right & 5 & 1 & 0 & 4 \\
\hspace{1.2em}2b\enspace Last estimate wrong & 4 & 0 & 0 & 4 \\
\addlinespace
\multicolumn{5}{@{}l}{\textit{Cathedral}} \\
\hspace{0.4em}All failed drives & 134 & 7 & 3 & 124 \\
\hspace{0.4em}1\enspace Never had a right estimate & 122 & 2 & 3 & 117 \\
\hspace{1.2em}1a\enspace No estimate at any step & 8 & 0 & 1 & 7 \\
\hspace{1.2em}1b\enspace Only wrong estimates & 114 & 2 & 2 & 110 \\
\hspace{0.4em}2\enspace Had a right estimate & 12 & 5 & 0 & 7 \\
\hspace{1.2em}2a\enspace Last estimate right & 9 & 5 & 0 & 4 \\
\hspace{1.2em}2b\enspace Last estimate wrong & 3 & 0 & 0 & 3 \\
\bottomrule
\end{tabular*}
\caption{\textbf{Most failed \OurMethod{} drives never had a right goal estimate.} Failed drives of \cref{tab:main-results}, as drive counts out of 600 per scene. A right estimate is within 0.5\,m and 15\textdegree{} of the goal. Each failed drive is in exactly one of the rows 1a, 1b, 2a and 2b, and the last three columns split a row by how the drive ended.}
\label{tab:failure-reasons}
\end{table}

\section{Goal Estimation details}
\label{sec:app_goal_localization}
This section gives the details of \cref{sec:goal_localization}.
It starts from the dense match of one keyframe, then covers the correspondence set over all keyframes and the PnP solve on it.
One test of the goal estimate follows.
It compares the correspondence set over all keyframes with the correspondences of the current keyframe alone (\cref{sec:app_multi}).

\subsection{Matching and collecting}
\begin{figure*}[t]
  \centering
  \includegraphics[width=\textwidth]{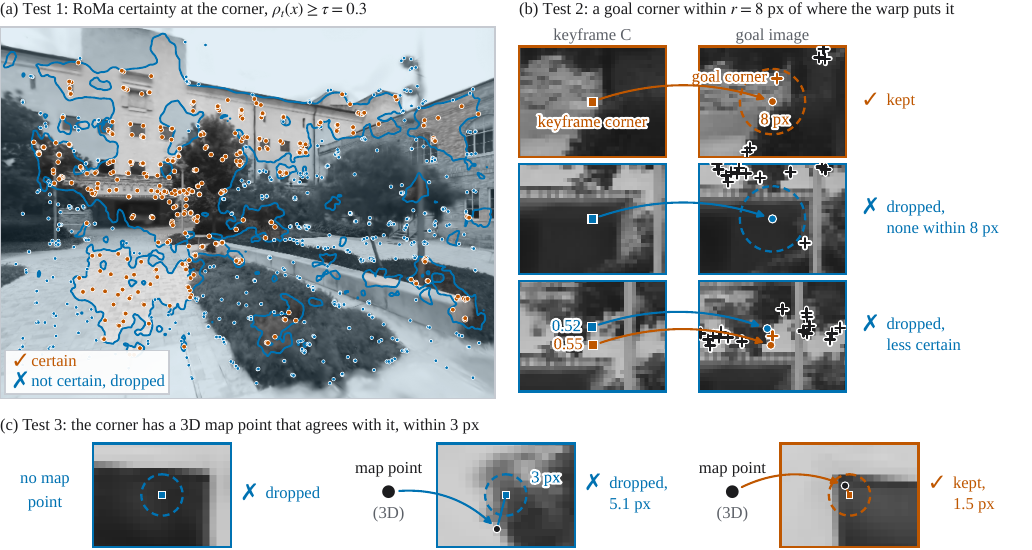}
  \caption{\textbf{A keyframe corner gives a correspondence only if it passes three tests.}
  Corners of keyframe C of \cref{fig:goal_localization} illustrate each test, orange with a check mark when the test accepts them and blue with a cross when it rejects them.
  (a)~In the blue-shaded area the RoMa certainty is below $\tau$, and the corners there are rejected.
  (b)~The arrow leads from a keyframe corner to the place where the warp puts it in the goal image. A goal corner (+) must lie within $r$ of that place (dashed ring), and of two corners that move to one goal corner, the more certain is kept.
  (c)~The corner needs a 3D map point, and that point, projected into the keyframe (black dot), must lie within 3 pixels of the corner (dashed ring).
  In this keyframe, 447 of the 1{,}109 corners pass (a), 172 pass (b) and 97 pass (c), where 69 have no map point and 6 have one that projects too far.}
  \label{fig:matching}
\end{figure*}

\paragraph{Matching.}
Matching turns each new keyframe into correspondences between the goal image and the visual SLAM map.
Our visual SLAM is ORB-SLAM3~\cite{campos2021orbslam3}, whose map points are ORB corners turned into 3D points, and we need correspondences between the goal image and this map.
We therefore work with ORB corners on both sides, the ORB corners of the keyframe (keyframe corners) and the ORB corners of the goal image (goal corners).
The goal corners are detected once.
The corners are matched through RoMa~\cite{edstedt2024roma}, a dense matcher.
We use the tiny outdoor RoMa model on $640 \times 480$ grayscale images, and for keyframe $K_t$ it gives a warp $w_t(x)$ into the goal image and a certainty $\rho_t(x) \in [0, 1]$ at every pixel $x$.
A keyframe corner $x$ gives a correspondence only if it passes three tests (\cref{fig:matching}).
First, its certainty must reach the threshold, $\rho_t(x) \ge \tau = 0.3$.
Second, the warp must put it near a goal corner.
We move $w_t(x)$ to the nearest goal corner within $r = 8$ pixels and discard it when there is none.
When several keyframe corners move to the same goal corner, the most certain one is kept.
Third, the keyframe corner must have a map point $X_j$ that projects within 3 pixels of it.
The third test checks the map point, not the match.
Visual SLAM places each map point where it best fits the observations in all the keyframes that observe it, so a point that projects far from the corner is not a reliable 3D position for what RoMa matched there.
A keyframe corner that passes all three gives the correspondence $(u_i, X_j)$ between its goal corner $u_i$ and its map point.

\begin{figure*}[t]
  \centering
  \includegraphics[width=\textwidth]{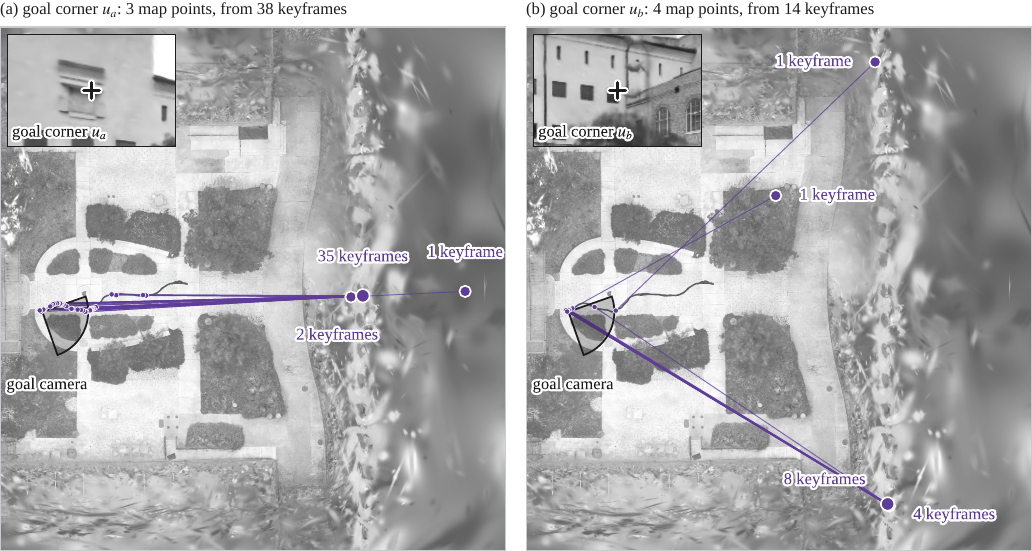}
  \caption{\textbf{The 3D points corresponding to a 2D goal corner feature.}
  One goal corner can correspond to several map points, and the count of each correspondence is the number of keyframes that produced it.
  Two goal corners of the drive of \cref{fig:goal_localization} are shown in the goal image (inset) and, with the set at the end of the drive, on a top-down view of the scene.
  A line joins a keyframe (small dot) to the map point (large dot) that this keyframe matched the goal corner to.
  (a)~One map point lies 12 and 14\,m from the two others, about 10\,m deeper in the view of the goal camera.
  (b)~Two map points lie 0.3\,m apart and appear as one dot, and two lie elsewhere, 36 and 48\,m from them.}
  \label{fig:collecting}
\end{figure*}

\paragraph{Collecting.}
The correspondences of every keyframe go into one set $\mathcal{C}_t$.
The goal corners are fixed, so several keyframes can produce the same correspondence.
Such a correspondence is stored once, with the number of keyframes that produced it as its count.
The set changes with the map.
When visual SLAM removes a map point, its correspondences are removed from the set, whereas a removed keyframe's correspondences stay in the set.
Within the set, one goal corner can have correspondences to more than one map point (\cref{fig:collecting}).
Repeated structure can match the goal corner to a wrong place, and a goal corner on an object boundary can match to a map point on the object and to one behind it.


\subsection{Goal pose from the correspondence set}
\label{sec:goal_pose_from_set}

PnP takes one map point per goal corner, and each goal corner is assigned the map point with the largest count.
When two goal corners have the same map point, the map point is assigned to the goal corner that has the larger count for it, and the other goal corner is matched again to one of the free map points.
A goal corner with none left is left unmatched.

We run PnP-RANSAC~\cite{fischler1981ransac,bradski2000opencv} on the chosen correspondences.
A correspondence is an inlier when its map point projects within 3 pixels of its goal corner.
The solve runs at most 1000 iterations at confidence 0.99 and returns no pose with fewer than 4 inliers.
We then refine the pose on the inliers by weighted least squares, weighting each inlier by the inverse of the pixel noise plus the map-point uncertainty projected into the goal image.
The map-point uncertainty comes from the visual SLAM map-point covariance, and a map point without one is given an isotropic 0.5\,m prior.
Together with the pose, the solve gives its $6 \times 6$ covariance $\Sigma_g(t)$, which combines the inlier residuals with the joint covariance of the inlier map points.

\subsection{Goal correspondences from one keyframe against many}
\label{sec:app_multi}

We isolate the effect of using goal correspondences from many keyframes by replaying every keyframe of recorded drives offline, 1,497 trials on Courtyard (110,426 keyframes) and 1,500 on Cathedral (300,681), with two correspondence sets and the same solver (RANSAC PnP, 1,000 iterations, 3 px, at least 4 inliers, then a least-squares refinement on the inliers). \emph{Single} uses only the goal correspondences found in the current keyframe. \emph{Multi} uses the correspondences chosen from the collected set $\mathcal{C}_t$, one map point per goal corner, the one with the largest count over all keyframes so far (\cref{sec:goal_pose_from_set}), at the map's current positions. We evaluate each set three ways: \emph{current}, the solve at this keyframe; \emph{hold latest}, the latest solve that RANSAC accepted (at least 4 inliers), with no check against the true goal; and \emph{hold best (Perfect)}, which counts a keyframe as right if any solve so far was right. Perfect needs the true goal; it bounds what any choice among past estimates could reach. The score is how often the goal estimate is right. At every keyframe of a trial we check the estimate: it is right when it is within 1\,m of the true goal (or within 0.25\,m and 5$^\circ$ for the strict test), and wrong when it is farther off or there is none. A trial's score is the percentage of its keyframes with a right estimate; the table averages this over trials, so each trial counts once.

A single keyframe rarely has enough goal correspondences: its median set is 5 on Courtyard and 3 on Cathedral, with fewer than four in 47\% and 51\% of keyframes; the Multi set has a median of 59 and 50. Multi is right more often under every readout (Table~\ref{tab:multi}). Within 1\,m, scoring the current solve, it raises the score from 44.5\% to 54.6\% on Courtyard (+10.1 [8.3, 12.0]\,pp, 95\% CI) and from 37.4\% to 45.3\% on Cathedral (+7.9 [6.7, 9.2]). When both sets use their latest estimate, the gap barely shrinks (+8.7 [7.0, 10.5] and +7.2 [6.1, 8.3]), so the gain is not only that Multi retains old evidence. Even when both sets get a perfect choice among their past estimates, Multi is still higher by a smaller margin (+1.9 [0.6, 3.2] and +2.6 [1.6, 3.6]). On the strict test the three gains are +7.1, +6.7 and +3.6\,pp on Courtyard and +4.9, +4.8 and +3.9 on Cathedral, all with CIs above 0.

Using many keyframes keeps producing right estimates from views that show little of the goal; it does not produce the first right estimate sooner. The median first right step is unchanged (0 steps), and the share of trials that are ever right rises only by 1.1 [0.0, 2.3]\,pp on Courtyard and 1.5 [0.7, 2.5] on Cathedral. Confidence intervals come from a bootstrap over the 300 cases of each scene. 

\pinfloat{table}{7}%
\begin{table}[t]
\centering
\small
\setlength{\tabcolsep}{3pt}
\begin{tabular}{@{}l*{6}{c}@{}}
\toprule
& \multicolumn{2}{c}{Current} & \multicolumn{2}{c}{Hold latest} & \multicolumn{2}{c}{Hold best (Perfect)} \\
\cmidrule(lr){2-3} \cmidrule(lr){4-5} \cmidrule(l){6-7}
Within & Single & Multi & Single & Multi & Single & Multi \\
\midrule
\multicolumn{7}{@{}l}{\textit{Courtyard}} \\
1\,m & 44.5 & \textbf{54.6} & 46.2 & \textbf{54.9} & 60.4 & \textbf{62.3} \\
0.25\,m, 5$^\circ$ & 34.2 & \textbf{41.3} & 34.7 & \textbf{41.4} & 47.4 & \textbf{51.0} \\
\addlinespace
\multicolumn{7}{@{}l}{\textit{Cathedral}} \\
1\,m & 37.4 & \textbf{45.3} & 38.3 & \textbf{45.5} & 52.0 & \textbf{54.6} \\
0.25\,m, 5$^\circ$ & 26.4 & \textbf{31.3} & 26.6 & \textbf{31.4} & 39.1 & \textbf{43.0} \\
\bottomrule
\end{tabular}
\caption{\textbf{Using the goal's correspondences from all keyframes so far (Multi) gives a right goal estimate more often than using the current keyframe alone (Single), however the estimate is scored.} Entries: how often the goal estimate is right, as the percentage of a trial's keyframes at which it is right, averaged over trials. Right means within 1\,m of the true goal, or within 0.25\,m and 5$^\circ$; no estimate counts as wrong. \emph{Current}: the solve at this keyframe. \emph{Hold latest}: the latest solve that RANSAC accepted (at least 4 inliers; no ground truth). \emph{Hold best (Perfect)}: right if any solve so far was right, which needs the true goal. Bold: the better of each pair; every Multi minus Single gain has a 95\% CI above 0 (bootstrap over the 300 cases of each scene).}
\label{tab:multi}
\end{table}

\section{Pose Classifier}
\label{app:PoseClassifier}
This section first derives the covariance of a goal estimate (\cref{app:goal-pose-cov}) and shows that it underestimates the goal pose error (\cref{app:cov-error}).
It then describes the classifier that judges an estimate in its place (\cref{app:classifier}) and compares it with the single cues and an SVM (\cref{app:pc_results}).

\subsection{Belief over the Goal Pose} 
\label{app:goal-pose-cov}

This subsection derives the goal-pose covariance that the localizer computes, the covariance from which the classifier's covariance cue and the view planning start.
It factors the joint distribution of the goal pose and the SLAM variables, writes the goal pose as the solution of a weighted PnP problem with the first-order covariance \eqref{eq:goal-pose-cov}, and propagates each map point's uncertainty into the weight of its residual \eqref{eq:residual-cov}.

\label{sec:belief-goal-pose}
We want the uncertainty $\boldsymbol{\Sigma_G}$ of the goal pose under the joint distribution $p(T_G, X_G, \mathcal{O}, T_{\text{SLAM}})$, where $T_{\text{SLAM}}$ are the camera poses from the SLAM and $\mathcal{O}$ stands for the other components.
$X_G$, $\mathcal{O}$ and $T_{\text{SLAM}}$ belong to the factor graph of the visual SLAM, which runs full bundle adjustment, so we marginalize the SLAM variables with the Schur complement~\cite{triggs2000}.
The distribution reduces to $p(\mathbf{T}_{G},X_G)$, which factors into

\begin{equation}
p(\mathbf{T}_{G},X_G)
=
\underbrace{
    p(\mathbf{T}_{G}\mid X_G)
}_{\text{PnP conditioning}}
\,
\underbrace{
    p(X_G)
}_{\text{SLAM marginal}} \ .
\label{eq:tg-xct-factor}
\end{equation}
The goal pose uncertainty is thus the uncertainty of the 3D goal features $X_G$, propagated through the PnP solve.

At time $t$, each index $i\in \mathcal{C}_t$ provides a goal-image pixel
$\mathbf{x}_{i}^{g}\in\mathbb{R}^{2}$ and a corresponding world-frame
map point $\mathbf{X}_{i}\in\mathbb{R}^{3}$. Let $X_{\mathcal{C}_t}=\{\mathbf{X}_{i}:i\in\mathcal{C}_t\}$.
Weighted PnP estimates the goal pose by minimizing the weighted
reprojection error~\cite{lepetit2009epnp},
\begin{equation}
\hat{\mathbf{T}}_{G}
=
\arg\min_{\mathbf{T}\in\mathrm{SE}(3)}
\mathbf{e}_G^{\top}\boldsymbol{\Omega}_G\mathbf{e}_G
,
\label{eq:weighted-pnp}
\end{equation}
where
$\mathbf{e}_G =
[\mathbf{e}_1^{\top},
\mathbf{e}_2^{\top},
... ,
\mathbf{e}_{\mathcal{C}_t}^{\top}
]^{\top}$ with
the residual $\mathbf{e}_{i}
=\mathbf{x}_{i}^{g}-\pi(\mathbf{X}_{i},\mathbf{T})\in\mathbb{R}^{2}$,
$\pi:\mathbb{R}^{3}\times\mathrm{SE}(3)\rightarrow\mathbb{R}^{2}$ is the
camera projection map.
With a local Gaussian approximation, the goal-pose covariance is
\begin{equation}
\boldsymbol{\Sigma}_{G}
=
\bigl(
\mathbf{J}_{G}^{\top}
\boldsymbol{\Omega}_{G}
\mathbf{J}_{G}
\bigr)^{-1},
\label{eq:goal-pose-cov}
\end{equation}
where $\boldsymbol{\Omega}_{G} = [\boldsymbol{\Omega}_{ij}]_{i,j=1}^{|\mathcal{C}_t|} \in \mathbb{R}^{2|\mathcal{C}_t| \times 2|\mathcal{C}_t|}$ is a block matrix composed of sub-matrices $\boldsymbol{\Omega}_{ij}$ representing the cross-information between residual errors $\mathbf{e}_i$ and $\mathbf{e}_j$,
and $\mathbf{J}_{G} = [\mathbf{J}_{1}^{\top}, \mathbf{J}_{2}^{\top}, \dots, \mathbf{J}_{|\mathcal{C}_t|}^{\top}]^{\top} \in \mathbb{R}^{2|\mathcal{C}_t| \times 6}$ is the stacked Jacobian of the residuals with respect to the goal pose.
$\mathbf{J}_{i}$ results in
\begin{equation}
\label{eq:point-interaction}
\resizebox{0.85\columnwidth}{!}{$\displaystyle
J_{v}=\begin{bmatrix}
-1/Z & 0 & x/Z \\
0 & -1/Z & y/Z
\end{bmatrix},\qquad
J_{\omega}=\begin{bmatrix}
xy & -(1+x^{2}) & y \\
1+y^{2} & -xy & -x
\end{bmatrix}$}
\end{equation}
for a 3D point $(X,Y,Z)$, the map point $\mathbf{X}_i$ expressed in the frame of
$\hat{\mathbf{T}}_{G}$, that projects to normalized image coordinates
$(x,y)=(X/Z,Y/Z)$.
$\boldsymbol{\Omega}_{G}$ weights the residuals in \eqref{eq:weighted-pnp}.
The link from the uncertainty of a map point to the weight of its residual is a
first-order covariance propagation. Let
$\boldsymbol{\Sigma}_{\mathbf{X}_{i}}\in\mathbb{R}^{3\times3}$ be the
marginal covariance of map point $i$, let
$\mathbf{J}_{\mathbf{X}_{i}}=\partial\pi/\partial\mathbf{X}_{i}
\in\mathbb{R}^{2\times3}$ be the reprojection Jacobian with respect to that
map point, and let $\mathbf{r}_{i}=\sigma_{\mathrm{px}}^{2}\mathbf{I}_{2}$ be the pixel
measurement noise covariance. Then $\boldsymbol{\Omega}_{i} =
\boldsymbol{\Sigma}_{\mathbf{e}_{i}}^{-1}$, where
\begin{equation}
\boldsymbol{\Sigma}_{\mathbf{e}_{i}}
=
\mathbf{r}_{i}
+
\mathbf{J}_{\mathbf{X}_{i}}
\boldsymbol{\Sigma}_{\mathbf{X}_{i}}
\mathbf{J}_{\mathbf{X}_{i}}^{\top}
.
\label{eq:residual-cov}
\end{equation}
Stacking over $i\in\mathcal{C}_t$ with an independence approximation gives
$\boldsymbol{\Omega}_{G}=\mathrm{blkdiag}(\boldsymbol{\Omega}_{i})_{i\in\mathcal{C}_t}$.
The view planning (\cref{app:active-loc}) and the classifier's covariance cue (\cref{app:classifier}) use this independence approximation.
The covariance that the solve of \cref{sec:goal_pose_from_set} reports keeps the joint covariance of the inlier map points instead, and \cref{app:cov-error} tests it.

\subsection{The covariance underestimates the goal pose error}
\label{app:cov-error}
The covariance that PnP reports is not a good representation of the goal pose error.
If the covariance were right, 97\% of the true goals would lie inside the 3$\sigma$ ellipsoid.
Only 26\% (Courtyard) and 28\% (Cathedral) lie inside (Tab.~\ref{tab:covariance_sigma}).
The table tests the covariance that the PnP pipeline reports.

\pinfloat{table}{3}%
\begin{table}[t]
\centering
\caption{\textbf{Covariance underestimates the actual pose error.} Share of true goals (\%) inside each ellipsoid of the reported covariance, over all 57k (Courtyard) and 104k (Cathedral) PnP goal estimates of the test drives. Parentheses: expected/observed. 95\,\% CIs within $\pm$2.8 points.}
\label{tab:covariance_sigma}
\small
\begin{tabular*}{\columnwidth}{@{\extracolsep{\fill}}lccc@{}}
\toprule
& Expected & \multicolumn{2}{c}{Observed} \\
\cmidrule(lr){2-2}\cmidrule(l){3-4}
& 3D Gaussian & Courtyard & Cathedral \\
\midrule
1$\sigma$ & 19.9 & \phantom{0}2.2 {\scriptsize(9.1$\times$)} & \phantom{0}2.7 {\scriptsize(7.5$\times$)} \\
2$\sigma$ & 73.9 & 12.2 {\scriptsize(6.0$\times$)} & 13.4 {\scriptsize(5.5$\times$)} \\
3$\sigma$ & 97.1 & 26.0 {\scriptsize(3.7$\times$)} & 27.6 {\scriptsize(3.5$\times$)} \\
\bottomrule
\end{tabular*}
\end{table}

\subsection{The classifier}
\label{app:classifier}
\label{app:goal_pose_covariance_theory}
We therefore judge an estimate with an MLP on three cues of its PnP solve.
The MLP has two hidden layers of 16 units, and the bin edges of its ten error ranges are 0.25, 0.5, 1, 2, 3, 5, 10, 15, and 20\,m.

\noindent\textbf{Three cues.}
All three cues come from the PnP inliers of one solve (\cref{sec:goal_pose_from_set}).
The inlier count $n$ is the number of inliers.
The inlier spread $s = \sqrt{2}\,\det(S)^{1/4}$ is computed after $\lceil 0.1\,n \rceil$ inliers are dropped.
Each drop removes the inlier with the largest Mahalanobis distance from the center of the remaining inliers under their covariance $S$, and $S$ is then refit.
The covariance cue uses the goal-pose covariance \eqref{eq:goal-pose-cov} with independent map points and a constant pixel noise, that is, with the block-diagonal weights of \eqref{eq:residual-cov}, each map point's own $3 \times 3$ covariance and $\sigma_{\mathrm{px}} = 1$ pixel, evaluated at the refined pose.
These are the weights of the pose refinement in \cref{sec:goal_pose_from_set}, so the localizer computes this covariance for every solve.
The MLP uses $\log \det \Sigma_{\text{pos}} = 6 \log r$, where $\Sigma_{\text{pos}}$ is the $3 \times 3$ position block of this covariance and $r$ its radius.

\noindent\textbf{Reasons for the two additional cues.}
Under the independence approximation, the information matrix that \eqref{eq:goal-pose-cov} inverts is a sum with one term $\mathbf{J}_i^{\top}\boldsymbol{\Omega}_i\mathbf{J}_i$ per inlier, so a larger inlier count $n$ adds information.
The rotation block $J_{\omega}$ of \eqref{eq:point-interaction} depends only on an inlier's normalized image position $(x, y)$, so a wider inlier spread $s$ makes it differ more between inliers, which constrains rotation.

\noindent\textbf{Training data.}
The MLP trains on 102k goal estimates from about 2,600 Courtyard drives.
Each estimate is a step at which the goal estimate changed, and a step that repeats an earlier step of the same drive in inlier count, error and reported covariance is left out.
Estimates with a missing cue are left out.
The label of an estimate is the range that holds its error, the distance between the estimated and the true goal-camera position.
Range 0 holds errors up to 0.25\,m, range $k$ for $k = 1, \dots, 8$ holds errors above the $k$-th bin edge and up to the $(k{+}1)$-th, and range 9 holds errors beyond 20\,m.
Of the training estimates, 36\% are within 0.25\,m, 57\% are within 2\,m, and 11\% are beyond 20\,m.

\noindent\textbf{Loss and training.}
The inputs $(s, \log \det \Sigma_{\text{pos}}, \log n)$ are standardized with the mean and standard deviation of the training estimates.
The hidden layers use ReLU, and a softmax over the ten ranges gives their probabilities.
Training minimizes the cross-entropy of the range labels plus an L2 penalty of weight $10^{-3}$, with Adam at a learning rate of $10^{-3}$ and batches of 200 estimates.
A random 10\% of the training estimates is held out from the gradient steps, and training stops once the share of held-out estimates whose most likely range is right has not improved for more than 10 epochs.
It ran 38 epochs and keeps the weights of epoch 27, the best on the held-out estimates.

\noindent\textbf{Reading $P(\text{error} \le \alpha)$ at any $\alpha$.}
The MLP gives the probability of each of the ten error ranges, and their running sum gives $P(\text{error} \le \alpha)$ at the nine bin edges.
For $\alpha$ between two edges, we interpolate the two neighboring values linearly in $\log \alpha$, because the edges are spaced roughly evenly in $\log \alpha$.
Below 0.25\,m, $P$ decreases linearly to 0 at $\alpha = 0$, and beyond 20\,m it keeps its value at 20\,m, which is why the chase test also requires $d \le 20$\,m.
Only the chase test uses $P$ between edges, since the stop test (0.5\,m) and the return to view coverage (5\,m) use bin edges.

\subsection{Judging goal estimates: further comparisons}
\label{app:pc_results}
\begin{figure}[t]
  \centering
  \includegraphics[width=\columnwidth]{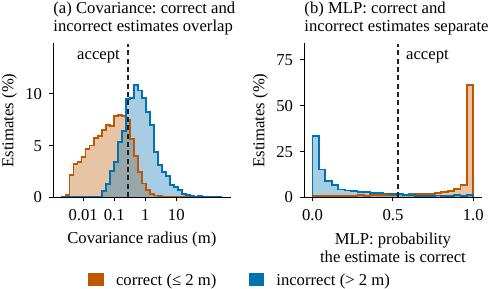}
  \caption{Covariance radius (a) and MLP $P(\text{correct})$ (b) of the goal estimates on Courtyard (57,397 estimates, 1,459 drives).
  Orange: correct, goal-camera position error ${\le}\,2$\,m. Blue: incorrect, error ${>}\,2$\,m. Each class sums to 100\%.
  Dashed line: accept cut, set on the training drives (radius ${\le}\,0.28$\,m; $P \ge 0.53$).}
  \label{fig:pc_hist}
\end{figure}

\begin{figure}[t]
  \centering
  \includegraphics[width=\columnwidth]{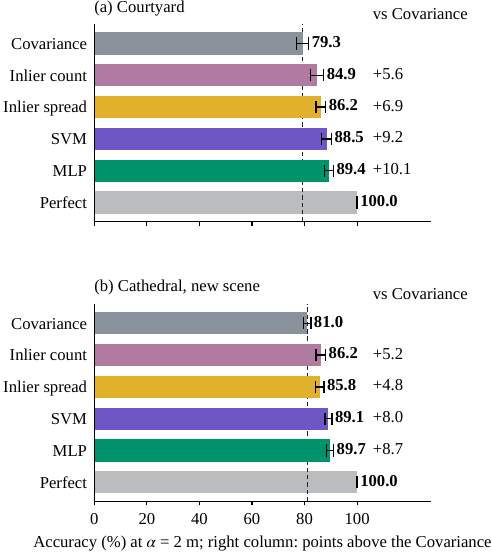}
  \caption{Accuracy of the three cues, the SVM and the MLP at $\alpha = 2$\,m on (a) Courtyard (57,397 estimates) and (b) Cathedral, new scene (104,107 estimates): the share of all estimates that each gets right.
  The dashed line marks the accuracy of the covariance; the right column gives each accuracy minus the accuracy of the covariance, in pp.
  Whiskers: 95\% bootstrap intervals over cases. Each cut is the cut with the highest accuracy on the training drives.
  Perfect: ground truth in the same rule.}
  \label{fig:pc_bars}
\end{figure}

We compare the three cues taken one at a time, the covariance radius $r$, the inlier count $n$ and the inlier spread $s$, with two classifiers on all three cues $(s, \log\det\Sigma, \log n)$, an SVM and the MLP.
The MLP and the SVM train on the training drives, which are Courtyard drives.
An estimate is correct at a threshold $\alpha$ when its position error is at most $\alpha$.
Each cue and each classifier gives an estimate one score.
It accepts the estimate as correct when the score is at least a fixed value, its cut, or for the covariance radius at most the cut.
Accuracy is the share of estimates on which this decision is right.
For each cue or classifier and each $\alpha$, we set the cut to the value with the highest accuracy on the training drives.
At $\alpha = 2$\,m, for example, the covariance radius accepts an estimate when $r \le 0.28$\,m and the MLP when its probability is at least 0.53 (\cref{fig:pc_hist}).
We test all five with these cuts, without retraining, on other Courtyard drives and on Cathedral.
The radii of incorrect estimates overlap the radii of correct estimates (Fig.~\ref{fig:pc_hist}a), so no radius cut separates them well; the MLP probability does (Fig.~\ref{fig:pc_hist}b).
Fig.~\ref{fig:pc_bars} shows the accuracy of all five at $\alpha = 2$\,m.
The radius $r$ and the covariance cut use the same variant as the MLP input (\cref{app:classifier}).

At $\alpha = 2$\,m, the MLP has an accuracy of 89.4\% on Courtyard and 89.7\% on Cathedral, and the covariance has 79.3\% and 81.0\%.
The best single cue (the inlier spread on Courtyard, the inlier count on Cathedral) has 86.2\% on both scenes.

Fig.~\ref{fig:pc_accuracy} shows the accuracy at every threshold.

\pinfloat{figure}{16}%

\section{Active goal localization details}
\label{app:active-loc}
This section follows the order of \cref{method:belief-Exploration}.
It covers how estimates become hypotheses, what a view can change in a hypothesis, how that change is predicted, what a failed view implies, and how the robot chooses the hypothesis to localize.

\subsection{Hypotheses and coverage exploration}
Estimates within 1\,m and $10^{\circ}$ of each other are merged into one hypothesis.
A merged hypothesis uses the pose and covariance of its member with the highest $P$, and its weight is the sum of its members' $P$.
The robot explores by view coverage while every estimate has $P < 0.3$ and the largest $P$ has not increased by more than $0.01$ for 20 steps.

\subsection{What a view can change}
The goal-pose covariance \eqref{eq:goal-pose-cov} is a weighted PnP covariance, determined by which goal corners are in the correspondence set $\mathcal{C}_t$ and by how much each one is weighted.
The Jacobian $\mathbf{J}_i$ of \eqref{eq:point-interaction} depends on where map point $\mathbf{X}_i$ lies in the frame of $\hat{\mathbf{T}}_G$.
We predict a view under its most likely measurement (\cref{app:predicted-cov}), so the view changes neither the map point nor the estimate, and $\mathbf{J}_i$ stays fixed.
What a view can change is (i) the weight $\boldsymbol{\Omega}_i$ of \eqref{eq:residual-cov}, through the uncertainty $\boldsymbol{\Sigma}_{\mathbf{X}_i}$ of a mapped goal corner (\emph{refinement}), and (ii) the number of rows of \eqref{eq:goal-pose-cov}, by mapping a goal corner that has no map point yet (\emph{expansion}).
Let $\mathcal{M}_t$ be the goal corners with a map point and $\mathcal{U}_t$ those without one.

\subsection{Depth for unmapped goal corners}
\label{app:depth-placement}
\begin{figure}
    \centering
    \includegraphics[width=\linewidth]{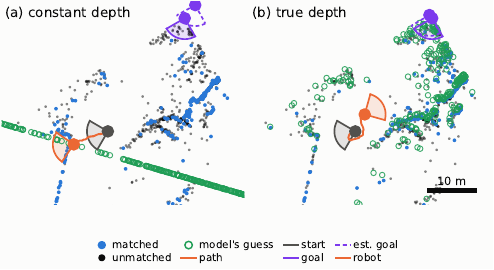}
    \caption{
    \textbf{%
    Depth changes where the robot looks%
    }. Case 019 at step 158 shows how the depth given to an unmapped goal corner (green circles) can change what the robot does next.
    \textbf{(a)} A constant depth puts every unmapped goal corner in front of the current camera, and the robot never turns around.
    \textbf{(b)} The ground-truth depth places unmapped goal corners behind the current camera, and the robot turns around.}
    \label{fig:depth-is-helpful}
    \vspace{-3mm}
\end{figure}

Depth Anything~3~\cite{depthanything3} gives a relative depth $\hat d$ for every pixel of the goal image, once per run.
Given a hypothesis $\hat{\mathbf{T}}_k$, each mapped goal corner $i\in\mathcal{M}_t$ has a metric depth $d_i$ in the frame of $\hat{\mathbf{T}}_k$.
We fit
$
a^\star,b^\star
    =
    \arg\min_{a,b}
    \sum_{i\in\mathcal M_t}
    \left(
        d_i - (a\hat d_i+b)
    \right)^2
$,
and each unmapped goal corner $j\in\mathcal U_t$ is placed along its pixel ray through $\hat{\mathbf{T}}_k$ at depth $a^\star \hat d_j + b^\star$.
When fewer than 8 mapped corners are available or $a^\star \le 0$, the corners use the depth of the metric Depth Anything~3 model unchanged.
\cref{fig:depth-is-helpful} shows a case where the depth changes which view the robot takes next.

\pinfloat{figure}{15}%

\subsection{Match probability}
\label{app:match-prob}
The gain of \eqref{eq:ig-ent} would otherwise assume that a view matches every goal corner in its image.
For goal corner $i$ at point $\mathbf{X}_i$ and a candidate camera at $\mathbf{c}$, let $\theta_i$ be the angle at $\mathbf{X}_i$ between the rays to the goal camera $\mathbf{c}_g$ and to $\mathbf{c}$, and $r_i = \lVert \mathbf{X}_i - \mathbf{c}\rVert / \lVert \mathbf{X}_i - \mathbf{c}_g\rVert$.
The probability that RoMa matches the corner from $\mathbf{c}$ is modeled as
\begin{equation}
p(\theta, r) = \frac{p_0}{1 + (\theta/\theta_0)^{a}} \cdot \frac{1}{1 + \exp\bigl((\ln r - \ln r_{1/2})/s\bigr)},
\label{eq:match-prob}
\end{equation}
which is flat for views closer than the goal camera and decreases beyond range ratio $r_{1/2}$.
The parameters are fitted by maximum likelihood to (keyframe, goal corner) pairs from simulated Courtyard drives in which the corner's true 3D point lies in the keyframe's image and is not occluded; a pair counts as matched when RoMa matches the corner and the keyframe pixel lies near the true projection.

\subsection{Predicted covariance after a view}
\label{app:predicted-cov}
We score a candidate pose $\mathbf{T}$ by the weights the goal corners would have after a frame taken there.
Let $\mathcal{V}(\mathbf{T})$ be the goal corners that project into the image at $\mathbf{T}$, using the map points for $\mathcal{M}_t$ and the depth-placed points (\cref{app:depth-placement}) for $\mathcal{U}_t$,
and let $\mathcal{D}(\mathbf{T})\subseteq\mathcal{V}(\mathbf{T})$ be those for which the sensor also measures depth.
The frame observes corner $i$ as
$\mathbf{z}_i=\mathbf{h}(\mathbf{X}_i,\mathbf{T})+\mathbf{n}_i$ with
$\mathbf{n}_i\sim\mathcal{N}(\mathbf{0},\mathbf{R})$ and Jacobian
$\mathbf{H}_i=\partial\mathbf{h}/\partial\mathbf{X}_i$.
Under the maximum-likelihood observation model~\cite{Platt-RSS-10} the
value of $\mathbf{z}_i$ is not needed, and the observation adds
information to each visible point,
\begin{equation}
\boldsymbol{\Sigma}_{\mathbf{X}_i}^{+}
=\bigl(\boldsymbol{\Sigma}_{\mathbf{X}_i}^{-1}
+\mathbf{H}_i^{\top}\mathbf{R}^{-1}\mathbf{H}_i\bigr)^{-1},
\qquad i\in\mathcal{V}(\mathbf{T}),
\label{eq:view-info}
\end{equation}
where an unmapped corner starts from
$\boldsymbol{\Sigma}_{\mathbf{X}_i}^{-1}=\mathbf{0}$.
For a rectified stereo pair with baseline $b = 0.12$\,m, a corner at depth $z$ in
the candidate camera gives $\mathbf{h}=(u_L,v,u_R)^{\top}$ with
$u_R=u_L-f_x b/z$ and $\mathbf{R}=\sigma_{\mathrm{px}}^{2}\mathbf{I}_3$,
and $\mathcal{D}(\mathbf{T})$ holds the corners that also project into
the right image.
A corner in $\mathcal{V}(\mathbf{T})\setminus\mathcal{D}(\mathbf{T})$
contributes only the monocular rows $(u_L,v)$, which refine a mapped
point but cannot map an unmapped one.
Corners not visible from $\mathbf{T}$ keep their current covariance.
Substituting $\boldsymbol{\Sigma}_{\mathbf{X}_i}^{+}$ into
\eqref{eq:residual-cov}--\eqref{eq:goal-pose-cov} over
$\mathcal{M}_t\cup\bigl(\mathcal{U}_t\cap\mathcal{D}(\mathbf{T})\bigr)$, with each corner's added weight scaled by $p(\theta_i, r_i)$ (\cref{app:match-prob}), gives the predicted
covariance $\boldsymbol{\Sigma}_k^{+}(\mathbf{T})$ of \eqref{eq:ig-ent}; one computation covers refinement and expansion.
The placed points decide only which views see a corner and the geometry of the predicted stereo observation; the covariance a corner is predicted to get comes from \eqref{eq:view-info}, not from the depth.
So that one image patch is not counted twice, at most one unmapped
corner is scored per $10$\,px neighborhood of the goal image, and none
within $10$\,px of a matched corner.

\subsection{One visibility prediction for goal views and novel views}
\label{app:visibility-reuse}
Negative evidence (\cref{method:belief-Exploration}) and view coverage (\cref{method:modes}) ask the same question of a keyframe $f$ and a camera pose $\mathbf{T}$: would an image taken at $\mathbf{T}$ match $f$?
Both compute it with one visibility prediction.
They differ in what $\mathbf{T}$ stands for, in which keyframes and points they use, and in the result each one returns.

\noindent\textbf{The shared prediction.}
Let $\mathcal{X}_f$ be the map points seen by keyframe $f$.
A camera at $\mathbf{T}$ is expected to re-find
\begin{equation}
\hat m(f,\mathbf{T}) = \sum_{\mathbf{X}_i\in\mathcal{X}_f} \mathbf{1}\bigl[\mathbf{X}_i \text{ projects into the image at } \mathbf{T}\bigr]\; p(\theta_i, r_i)
\label{eq:refind}
\end{equation}
of them, where $p$ is the match probability of \eqref{eq:match-prob} with $f$ in the place of the goal camera and $\mathbf{T}$ in the place of the candidate camera.
Occlusion between $\mathbf{T}$ and the points is ignored.
The two images count as matching when at least $n_{\min} = 64$ points are re-found.
The number re-found, $N$, is modeled as negative binomial with mean $\hat m(f,\mathbf{T})$ and dispersion 1.8, so the chance of a match is
\begin{equation}
b(f,\mathbf{T}) = \Pr\bigl[N \ge n_{\min}\bigr].
\label{eq:visibility}
\end{equation}
Both quantities below are kept on one lattice of camera poses, with 0.5\,m cells and 8 headings, and both are capped at 0.95.

\noindent\textbf{Goal views: negative evidence.}
\label{app:negative-evidence}
SLING~\cite{wasserman2022lastmile} and AnyImageNav~\cite{deng2026anyimagenav} return to searching after a failed match and keep no record of which goal poses the failed view excludes.
Here $\mathbf{T}$ is a pose from which the goal image may have been taken, and $b^\star(\mathbf{T}) = 1 - w(\mathbf{T})$, which starts at 0, is how strongly the keyframes so far exclude it.
A keyframe that matches fewer than $n_{\min}$ goal corners is a miss.
It excludes the poses at which it should have matched:
$b^\star(\mathbf{T}) \leftarrow \min\bigl(0.95,\ \max(b^\star(\mathbf{T}),\, b(f,\mathbf{T}))\bigr)$.
Consecutive keyframes contain the same scene, and a driving robot cannot avoid similar views as the camera of Ye and Tsotsos does~\cite{ye_tsotsos_1999}, so only the strongest miss is evidence against a pose.
Revisiting a scene therefore cannot exclude the true goal.
For a miss, $\mathcal{X}_f$ holds only the points of $f$ farther than 40 pixels from every pixel that $f$ did match to the goal image, since the matched part of $f$ is evidence for the goal, not against it.
A keyframe that matches at least $n_{\min}$ goal corners raises the weight again at the poses at which it should match,
$b^\star(\mathbf{T}) \leftarrow b^\star(\mathbf{T})\,\bigl(1 - b(f,\mathbf{T})\bigr)$, with all its points.
The match probability inside $b$ is fitted to our goal-image matcher (\cref{app:match-prob}), since learned landmark visibility~\cite{alcantarilla_visibility_2010} predicts whether a point is seen, not whether the matcher re-finds it.

\noindent\textbf{Novel views: view coverage.}
Here $\mathbf{T}$ is a pose from which the robot could take its next view, and $c(\mathbf{T})$ is how much of that view the keyframes so far have already covered.
Every SLAM keyframe counts, with all its points, whether or not it matched the goal image:
$c(\mathbf{T}) \leftarrow \min\bigl(0.95,\ \max(c(\mathbf{T}),\, b(f,\mathbf{T}))\bigr)$,
and nothing decreases $c$.
Coverage uses the SLAM keyframes only, never the goal matches, so it is the same for every method that explores with it.
The value-to-go of VC (\cref{app:modes}) needs the coverage that a view from a pose $\mathbf{v}$ would add, before any keyframe exists there.
Without points, it uses the mean of $b$ over keyframe--pose pairs of replayed drives, tabulated by the relative pose of $\mathbf{T}$ to $\mathbf{v}$, as $K(\mathbf{T}\mid\mathbf{v})$, and scores the view by $\sum_{\mathbf{T}} \max\bigl(0,\ K(\mathbf{T}\mid\mathbf{v}) - c(\mathbf{T})\bigr)$.

\noindent\textbf{Where the two diverge.}
A view the robot has covered is not a goal pose it has excluded (\cref{tab:visibility-reuse}).
At the true goal, $c$ increases as soon as the robot has taken a view there, while $w$ stays near 1, because the keyframes there match the goal image.
Using $c$ where $w$ belongs would lower the weight of the goal as soon as the robot has a view of it, and using $w$ where $c$ belongs would make view coverage return to scenes it has already covered.
The active localizer gain and the rule that excludes estimates therefore use $w$ (\cref{method:belief-Exploration,method:state-machine}), and view coverage uses $c$ (\cref{eq:J-VC}).

\pinfloat{table}{8}%
\begin{table}[t]
\centering
\footnotesize
\setlength{\tabcolsep}{3pt}
\begin{tabular*}{\columnwidth}{@{\extracolsep{\fill}}lll@{}}
\toprule
 & Negative evidence $w$ & View coverage $c$ \\
\midrule
Pose $\mathbf{T}$ is & where the goal image & where the robot \\
 & may have been taken & may take its next view \\
Keyframes used & those that miss the goal & all \\
Points used & not matched to the goal & all \\
A later goal match & increases $w$ again & changes nothing \\
Depends on goal image & yes & no \\
Used by & AL gain, setting & VC reward and \\
 & estimates aside & value-to-go \\
\bottomrule
\end{tabular*}
\caption{\textbf{One visibility prediction, two uses.} Both columns are built from $b(f,\mathbf{T})$ of \eqref{eq:visibility}.}
\label{tab:visibility-reuse}
\end{table}

\subsection{Choosing the hypothesis}
\label{app:choose-hypothesis}
Candidate poses are the centers of a 2\,m grid with 16 headings, over the box around the robot, the hypotheses and their mapped goal corners (padded by 3\,m, at most 40\,m from the robot), at which the robot's body fits, plus the camera pose of every hypothesis.
This grid is separate from the finer lattice that holds $w$ (\cref{app:visibility-reuse}).
Each weight $P$ carries a floor of $0.001$, so that a map exists even when every $P$ is $0$.
Hypothesis $k$ scores each candidate pose by its map $m_k(\mathbf{T}) = P_k\, w(\mathbf{T})\, g_{\mathrm{IG},k}(\mathbf{T})$, with $P_k$ the sum of its members' weights, and the robot localizes the hypothesis whose map has the highest maximum.
Only the five hypotheses with the largest weight are scored, and a hypothesis with fewer than 3 mapped goal corners is not scored.
The robot keeps the hypothesis it is localizing until another hypothesis's map has a maximum more than 20\% higher, so it does not alternate between hypotheses of similar value.
The chosen map is the reward that the controller sums along each sampled trajectory (\cref{eq:J-AL}).
The maps are rebuilt every 5 steps, or at once when an estimate they were built from leaves the set of estimates.

\section{Modes of drive details}
\label{app:modes}

\noindent\textbf{The robot's map.}
The robot plans with a map it builds while it drives.
A $360^{\circ}$ line-of-sight sensor marks the obstacles within 10\,m of the poses driven so far, written at the poses SLAM reports; cells the sensor has not observed count as free.
\cref{app:sim-lidar} describes the simulated sensor.
Every cost and every collision test in \cref{method:modes} uses this map; only the simulator's own collision check uses the true scene.

\noindent\textbf{Candidate paths.}
The sampler~\cite{poyrazoglu2026uncertainty} draws 512 candidate paths over a horizon of 5\,s, or 25 steps of 0.2\,s, within the speed limits of the base ($\pm 2.5$\,m/s, 4\,m/s$^{2}$).
A path is cut at its first state that comes within 0.10\,m of an obstacle on the map, and at its first state that violates a control barrier on the clearance along the path of the hardest brake.
After the cut, the path ends at its last free state.

\noindent\textbf{Time to go.}
The CH cost \eqref{eq:J-CH} assigns each pose a cost equal to the time the robot needs to reach $\hat{\mathbf{T}}$:
\begin{equation}
\tau(\mathbf{T}_s,\hat{\mathbf{T}}) = \max\bigl(T(D),\, T_{\mathrm{RS}}\bigr).
\end{equation}
$D$ is the distance around the walls of the map, from a Dijkstra field over the map, and $T(D)$ is the time to drive it from rest to rest at the speed limits.
$T_{\mathrm{RS}}$ is the time of the fastest Reeds--Shepp path for the robot's tightest turn (0.915\,m), with every forward and reverse leg driven from rest to rest.
Far from the estimate, $D$ is the larger term and routes the robot around obstacles; close to it, $T_{\mathrm{RS}}$ is the larger term and sets the heading.
A straight-line distance with a heading term gives a heading correction at the estimate almost zero cost, so near a goal next to an obstacle the robot stops short of the estimate's heading.
In CH, two MPPI refinement passes of 500 samples around the best candidate follow the sampler.

\noindent\textbf{VC and AL.}
The VC and AL costs, \eqref{eq:J-VC} and \eqref{eq:J-AL}, add two terms: a sum of rewards along the path, and a value-to-go.
In the sum, $\gamma = 0.95$ per step, and a lattice cell that the path visits a second time adds nothing.

\noindent\textbf{Value-to-go.}
The sum uses only the poses a path reaches within its horizon.
A path that heads toward a region with much reward left, but farther away than the horizon, scores no better than a path that stays.
The value-to-go includes that farther reward.
We divide the map into 4\,m squares $B$, each holding a reward $R_B$ summed over its poses: in VC, how much new view a look from each pose would add; in AL, the map $m_k$.
The value of a position $\mathbf{p}$ adds up every square's reward, discounted by the distance $d(\mathbf{p},B)$ in meters that the robot must drive around the walls to reach the square:
\begin{equation}
V(\mathbf{p}) = \sum_{B} R_B\; 0.95^{\,d(\mathbf{p},B)}.
\end{equation}
A square 14\,m away thus counts about half as much as a square at $\mathbf{p}$.
The score of a path is the rise in value it produces: the mean of $V$ over the path's positions $\mathbf{p}_s$, discounted by $\gamma$, minus $V$ at the robot's position $\mathbf{p}_0$,
\begin{equation}
V(\mathcal{T}) = \frac{\sum_{s=1}^{h}\gamma^{s-1}V(\mathbf{p}_s)}{\sum_{s=1}^{h}\gamma^{s-1}} - V(\mathbf{p}_0).
\end{equation}
This is the $V_{\mathrm{VC}}(\mathcal{T})$ of \eqref{eq:J-VC} and the $V_{\mathrm{AL}}(\mathcal{T})$ of \eqref{eq:J-AL}.

\noindent\textbf{Scaling and horizon.}
Each of the two terms is min-max scaled over the candidate paths, and the scaled value-to-go is weighted by $\lambda = 4$ before the two are added.
In AL, $m_k$ is first divided by its largest value over the lattice, so that the best pose has value 1, as in VC.
This division does not change which path is chosen, since the min-max scaling cancels it; it sets the scale for the horizon rule.
When the best path gains less than half of what its first 5\,s could, the horizon grows by 2\,s, up to 15\,s, and it returns to 5\,s once nearby poses have value again.

\section{State machine details}
\label{app:state-machine}

\noindent\textbf{Excluding estimates.}
An estimate is discarded for good when the robot's map contains no path from the robot to it, or when the robot's body does not fit at its pose.
An estimate is excluded while the weight $w$ at its pose is at its floor of 0.05 (\cref{app:negative-evidence}); a later keyframe that matches the goal image raises $w$ again, and the estimate returns.
An estimate that fails the arrival check is discarded for good, together with every copy of it at the same pose.
The robot runs the arrival check when its last move passes within $\delta_{\text{pos}} = 0.2$\,m and $\delta_{\text{rot}} = 6^{\circ}$ of the estimate it is chasing, by its own SLAM pose, which is tighter than the success thresholds of 0.5\,m and $15^{\circ}$.

\noindent\textbf{Chase test: the 3\,m floor and the 20\,m limit.}
Close to an estimate, $P(\text{error} \le d)$ requires an error below $d$, a few meters or less, which can make the classifier reject a right estimate.
Evaluating the test at no less than 3\,m allows the robot to drive the last few meters to the estimate, which takes little time, and the arrival check then tests the estimate there.
The classifier's error ranges end at 20\,m, so beyond 20\,m $P(\text{error} \le d)$ would be computed as $P(\text{error} \le 20\,\text{m})$ and accept far estimates whose error is unknown; the robot therefore chases only within 20\,m.

\noindent\textbf{Keeping the chased estimate.}
Without the keep rule, the robot always considers the newest estimate.
A newer estimate from a few matches can then make the robot abandon the chase of a right estimate.

\noindent\textbf{No gain anywhere.}
If no pose on the AL map gains, the robot covers views for that step, even with a live set that is not stalled.

\noindent\textbf{Returning to view coverage.}
``Has not risen'' means that the largest $P_k$ has not risen by more than 0.01 from one step to the next.
Without a return, a live set of wrong estimates keeps the robot in AL for the whole drive.
In an earlier version of the state machine without this return, the drive of Courtyard case 475 was in AL for 243 steps, while no live estimate had $P(\text{error} \le 5\,\text{m})$ above 0.05, and it failed.
Returning as soon as every $P_k < 0.3$ would also leave AL while a weak estimate is still rising, and a rising estimate may still be right, so the robot returns only after the largest $P_k$ has not risen for 20 steps.

\noindent\textbf{Where each decision is measured.}
For the arrival check, the runs of \cref{tab:rejection}, which chase every estimate, compare a robot that stops at the first estimate it reaches with a robot that runs the check.
Wrong stops decrease from 14.1\% to 0.9\% of the drives on Courtyard and from 11.2\% to 0.4\% on Cathedral, while 3 of 777 and 1 of 736 arrivals at right estimates are rejected (\cref{tab:stop-check-full}).
For the chase test, chase steps that meet it move the robot closer to the true goal more often than chasing every estimate does (\cref{fig:chase_distance}).
For the order of the modes, \cref{sec:ablation} measures chasing before an estimate is sure against waiting for a sure one, and driving with and without AL.
AL raises success in both scenes, and once AL runs, the chase rule changes success little.
The return to view coverage depends on the drive described above.
The keep rule, the 3\,m floor, the 20\,m limit, the arrival tolerances $\delta_{\text{pos}}$ and $\delta_{\text{rot}}$, the levels of the return to view coverage and the rules that exclude an estimate for a missing path or for $w$ at its floor were not varied on their own.
\Cref{tab:constants} lists constants set by hand.

\section{Experiment details}
\label{sec:app_experiments}

\label{app:stop-check}
\pinfloat{table}{6}%
\begin{table}[t]
\centering
\footnotesize
\setlength{\tabcolsep}{2pt}
\begin{tabular*}{\columnwidth}{@{\extracolsep{\fill}}lrrr@{}}
\toprule
 & No Check & Check & Change [95\% CI] \\
\midrule
\multicolumn{4}{@{}l}{\emph{Courtyard, 900 drives}} \\
\hspace{0.4em}Success (\%) $\uparrow$ & 79.4 & 86.3 & +6.9 [4.2, 9.4] \\
\hspace{0.4em}Wrong stops (\%) $\downarrow$ & 14.1 & 0.9 & $-$13.2 [$-$16.2, $-$10.7] \\
\hspace{0.4em}Time out (\%) $\downarrow$ & 6.4 & 12.8 & +6.3 [3.9, 9.0] \\
\hspace{1.2em}goal never found & 5.4 & 10.7 & +5.2 [2.9, 7.8] \\
\hspace{1.2em}goal found & 1.0 & 2.1 & +1.1 [0.0, 2.3] \\
\hspace{0.4em}Success $\times$ time left $\uparrow$ & 62.8 & 66.4 & +3.6 [1.8, 5.2] \\
\hspace{0.4em}Wrong estimates rejected $\uparrow$ & 0/126 & 145/150 & \\
\hspace{0.4em}Right estimates rejected $\downarrow$ & 0/707 & 3/777 & \\
\addlinespace
\multicolumn{4}{@{}l}{\emph{Cathedral, 900 drives}} \\
\hspace{0.4em}Success (\%) $\uparrow$ & 78.2 & 82.1 & +3.9 [1.2, 6.6] \\
\hspace{0.4em}Wrong stops (\%) $\downarrow$ & 11.2 & 0.4 & $-$10.8 [$-$13.7, $-$8.1] \\
\hspace{0.4em}Time out (\%) $\downarrow$ & 10.6 & 17.4 & +6.9 [4.4, 9.8] \\
\hspace{1.2em}goal never found & 9.9 & 15.6 & +5.7 [3.2, 8.3] \\
\hspace{1.2em}goal found & 0.7 & 1.9 & +1.2 [0.3, 2.2] \\
\hspace{0.4em}Success $\times$ time left $\uparrow$ & 57.4 & 58.6 & +1.3 [$-$0.4, 2.8] \\
\hspace{0.4em}Wrong estimates rejected $\uparrow$ & 0/101 & 133/137 & \\
\hspace{0.4em}Right estimates rejected $\downarrow$ & 0/699 & 1/736 & \\
\bottomrule
\end{tabular*}
\caption{\textbf{The stop check removes almost all wrong stops.} Cases 1--300 of each scene, three drives per case. No Check: the robot stops at the first goal estimate it reaches. Check: in these runs, the robot stops only if the classifier gives $P(\text{error} \le 0.25\,\text{m}) \ge 0.7$; otherwise it rejects the estimate, marks the place it reached as excluded (later estimates within 1\,m and 30$^\circ$ of that place are skipped) and searches again. \OurMethod in \cref{tab:main-results} stops at $P(\text{error} \le 0.5\,\text{m}) \ge 0.7$ instead. Success: the robot ends within 0.5\,m and 15$^\circ$ of the goal, stopped or at the step limit (9 and 5 of the Courtyard successes and 5 and 4 of the Cathedral ones never stopped). Wrong stop: the robot stopped anywhere else. Time out: no stop within the step limit and not at the goal (drives that collided are counted here: Courtyard 0 and 1; Cathedral 2 and 2); goal found: at some step the robot had a right estimate, one within 0.5\,m and 15$^\circ$ of the goal. Rejected: rejected estimates / arrivals at such estimates; a perfect check rejects all wrong estimates and no right ones. The two estimate rows score the estimated pose and the other rows the robot's pose, so near the 0.5\,m and 15$^\circ$ border they can differ: 2 of the 8 Courtyard and all 4 Cathedral wrong stops with the Check came at right estimates. Change: Check minus No Check on the same cases and seeds, per 100 drives, with a 95\% bootstrap interval over cases.}
\label{tab:stop-check-full}
\end{table}

\subsection{How SLING runs on our robot}
\label{app:baselines}
SLING~\cite{wasserman2022lastmile} matches the goal image to the current camera image with SuperPoint and SuperGlue~\cite{sarlin2020superglue}, lifts the matches to 3D with depth, and solves PnP with EPnP~\cite{lepetit2009epnp} and RANSAC.
It switches from exploring to driving when at least 50 matches have depth, PnP succeeds, and the goal is closer than a distance limit, and it tries this at every step.
We keep these steps, the match confidence of 0.5, and the 50 matches that SLING's paper gives for $640\times480$ images.
Eight things differ.
(1) Our camera has a 90\textdegree{} field of view where SLING's $640\times480$ setting has 120\textdegree, so a view here contains less of the scene and the same 50 matches are a stricter test.
(2) SLING gets depth and its own pose from the simulator. Here depth comes from stereo matching on the robot's image pair and the pose from ORB-SLAM3, as for \OurMethod.
(3) We use the outdoor SuperGlue weights and a distance limit of 40\,m instead of the 4\,m that SLING tuned indoors.
(4) SLING computes the distance and the bearing of the goal from the PnP translation, which is expressed in the goal camera's axes. We use the position of the goal camera in the robot's frame, which does not depend on how the goal camera is turned.
(5) SLING keeps a distance and a bearing. We keep the full pose from PnP, since success here also requires the heading.
(6) SLING gives its goal to a grid planner for a robot that turns in place. SLING does not include that planner, and on its own real robot it used the robot's model predictive controller. We do the same, so SLING's goal goes to the controller of our chase mode (\cref{method:modes}).
(7) While the robot drives, the check runs again at every step, and a failed check sends the robot back to VC, as in the method figure of SLING's paper and its recovery ablation. SLING's released code checks once and then drives for at most 100 steps without checking again.
(8) The robot stops when it is within 0.2\,m and 6\textdegree{} of SLING's estimate, and no classifier checks that stop.
Differences (3), (4), (5) and (7) help SLING in our scenes, (1) and (2) make its task harder than in its own benchmark, and (6) and (8) are the same for every row of \cref{tab:main-results} that has no classifier.

\subsection{Hand-set constants}
\label{app:constants}
\Cref{tab:constants} lists constants that we set by hand.
Every \OurMethod drive of \cref{tab:main-results} uses these values in both scenes.

\pinfloat{table}{9}%
\begin{table}[t]
\centering
\caption{\textbf{Constants set by hand.} Every \OurMethod drive of \cref{tab:main-results} uses these values in both scenes. Not listed are the classifier's error bins (\cref{method:judging-goal-estimates}) and the sampler and barrier settings of the controller (\cref{app:modes}).}
\label{tab:constants}
\small
\begin{tabular*}{\columnwidth}{@{\extracolsep{\fill}}lr@{}}
\toprule
Constant & Value \\
\midrule
\multicolumn{2}{@{}l}{\textit{Chase test}} \\
\quad threshold $\beta$ & 0.7 \\
\quad floor on the test distance & 3\,m \\
\quad chase only within & 20\,m \\
\quad keep the chased estimate unless &  \\
\quad \quad a newer one has higher $P$ & yes \\
\multicolumn{2}{@{}l}{\textit{Stop test}} \\
\quad $\alpha_{\text{stop}}$, $\beta_{\text{stop}}$ & 0.5\,m, 0.7 \\
\quad position tolerance $\delta_{\text{pos}}$ & 0.2\,m \\
\quad heading tolerance $\delta_{\text{rot}}$ & $6^{\circ}$ \\
\multicolumn{2}{@{}l}{\textit{Return to VC}} \\
\quad every $P_k$ below, for & 0.3, 20 steps \\
\multicolumn{2}{@{}l}{\textit{Hypotheses}} \\
\quad weight $P_k = P(\text{error} \le \cdot)$ & 5\,m \\
\quad merged within & 1\,m, $10^{\circ}$ \\
\quad scored at most & 5 \\
\quad switch margin & 20\% \\
\multicolumn{2}{@{}l}{\textit{AL candidate grid}} \\
\quad spacing, headings & 2\,m, 16 \\
\quad rebuilt every & 5 steps \\
\multicolumn{2}{@{}l}{\textit{VC and AL cost}} \\
\quad discount $\gamma$ & 0.95 \\
\quad value-to-go weight $\lambda$ & 4 \\
\quad value-to-go discount, square & 0.95 per m, 4\,m \\
\quad horizon $h$ (grows by, up to) & 5\,s (2\,s, 15\,s) \\
\multicolumn{2}{@{}l}{\textit{Negative evidence}} \\
\quad range of $w$ & $[0.05, 1]$ \\
\quad view lattice spacing, headings & 0.5\,m, 8 \\
\quad dispersion of the match count & 1.8 \\
\quad excluded around a matched pixel & 40\,px \\
\multicolumn{2}{@{}l}{\textit{Time to go $\tau$}} \\
\quad tightest turn radius & 0.915\,m \\
\quad speed and acceleration limits & 2.5\,m/s, 4\,m/s$^2$ \\
\multicolumn{2}{@{}l}{\textit{Goal localization}} \\
\quad RoMa certainty threshold & 0.3 \\
\quad snap radius, reprojection gate & 8\,px, 3\,px \\
\quad PnP inliers at least & 4 \\
\quad prior of a map point without covariance & 0.5\,m \\
\multicolumn{2}{@{}l}{\textit{Evaluation}} \\
\quad success within & 0.5\,m, $15^{\circ}$ \\
\bottomrule
\end{tabular*}
\end{table}

\providecommand{\rep}[1]{{\scriptsize\,(#1)}}  %

\section{Other baselines}
\label{app:other-baselines}
Two questions remain after \cref{tab:main-results}.
Why is classical visual servoing not a baseline (\cref{app:other-vs}), and why is SLING~\cite{wasserman2022lastmile} the only image-goal navigation method we compare with (\cref{app:other-imagenav})?
We answer both with the experiments we ran.

\subsection{Classical visual servoing}
\label{app:other-vs}
Visual servoing has two classical approaches.
Position-based visual servoing (PBVS) lowers the error between the current and the goal camera pose, and image-based visual servoing (IBVS) lowers the error between the current and the goal image positions of the features~\cite{hutchinson1996tutorial,chaumette2006visual}.
At each step, both command the velocity that lowers this error most.
Even for a camera that moves freely, IBVS may reach a local minimum, and its features may leave the view when the goal is far. PBVS, which does not control the image, cannot ensure that the target stays in view~\citeS{chaumette1998potential}.
Neither law has a term for obstacles.

\pinfloat{figure}{17}%
\begin{figure}[t]
    \centering
    \includegraphics[width=\linewidth]{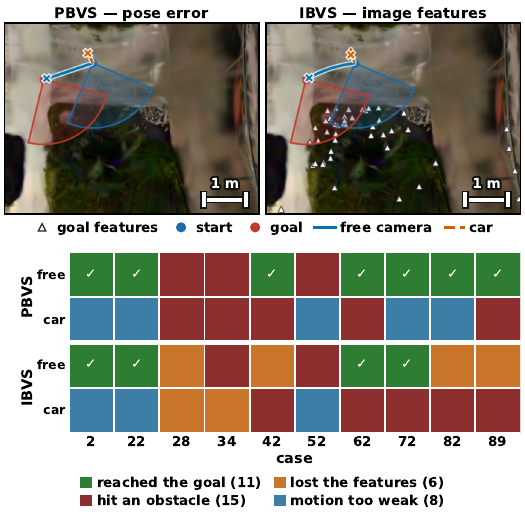}
    \caption{\textbf{A car cannot servo to the goal with PBVS or IBVS, even with perfect perception.} Top: one case, in which the free camera reaches the goal and the car does not. Bottom: how each of the 40 drives ended (10 cases, PBVS and IBVS, free camera and car).}
    \label{fig:prop_control}
\end{figure}

\noindent\textbf{PBVS and IBVS on a car.}
We test both laws with perfect perception, so that only control can fail (\cref{fig:prop_control}).
PBVS is given the true goal pose, and IBVS the true feature correspondences and depths.
A drive has no step budget and ends when it reaches the goal (within 0.10\,m and 5\textdegree), collides or stops moving.
A free camera reaches the goal in 11 of 20 drives (PBVS in 7 of 10, IBVS in 4 of 10).
The car reaches it in none of 20.
In the case of \cref{fig:prop_control}, the goal is 1.22\,m away and 1.19\,m of that is sideways, a motion the car cannot make in one step.
Of the 29 failed drives, 15 entered an obstacle, 8 stopped moving although a command that lowered the error existed, and 6 had too few features in view to compute a command.
All 8 that stopped moving are car drives.
To lower the error $\mathbf{e}$, the free camera can slide sideways like a crab, with almost no turning, which a car cannot do.
More rigorously, the free camera commands any camera velocity $\boldsymbol{\xi}\in\mathbb{R}^6$, whereas the car commands only its speed and steering angle $\mathbf{u}\in\mathbb{R}^2$, so by the chain rule $\partial\mathbf{e}/\partial\mathbf{u} = (\partial\mathbf{e}/\partial\boldsymbol{\xi})(\partial\boldsymbol{\xi}/\partial\mathbf{u})$.
The first factor alone gives the free camera's velocity that lowers the error most, and in the case of \cref{fig:prop_control} this velocity is a sideways slide: at the first step, the law asks for 0.307\,m/s, of which 0.304\,m/s is sideways.
The second factor is the car's motion constraint: a camera on a car moves sideways only while the car turns, and the car turns only while it drives.
The free camera's velocity is therefore nearly perpendicular to every velocity the car can make, and the car can carry out only 0.019\,m/s of it.
The two are not exactly perpendicular: at every step of every drive, some car command still lowered the error, but by too little to move the car.

\noindent\textbf{MPC on a car.}
Model predictive control (MPC) plans the maneuvers that a car needs and avoids obstacles, but it still needs a goal pose at every step.
VC + SLING in \cref{tab:main-results} is this case.
Our MPC drives the car to the goal pose that SLING solves from the current view (\cref{app:baselines}).
However, SLING has no goal pose estimate once the goal is out of view, whereas in the replayed drives of \cref{sec:robust} our estimate is right (within 0.25\,m and 5\textdegree) on 78\% of the steps in the median drive.
On Cathedral, VC + CH (no classifier), which drives the same MPC to our estimate, also without the classifier, succeeds more often than VC + SLING (61.0$\rightarrow$76.0, +15.0\,pp, 95\% interval 10.8 to 19.2).
On Courtyard, it also succeeds more often (69.3$\rightarrow$73.2, +3.8\,pp, 95\% interval $-0.8$ to 8.2) and has a higher Pace (51.0$\rightarrow$55.3, +4.3\,pp, 95\% interval 0.9 to 7.8).

\noindent\textbf{Visual servoing with visual SLAM.}
More recent visual servoing takes its feedback from visual SLAM, so the controller has a goal pose after the goal leaves the view.
Li \etal~\cite{li2019general,li2022bridging} are the work of this kind closest to ours (\cref{sec:related}).
Neither paper releases code, so we compare the two designs.
They register the goal image once, against the first image of the drive.
An essential matrix from 2D--2D matches gives the goal pose up to scale, and one 3D--2D correspondence with the initial map gives the scale.
They prefer this to PnP because few of the shared features are triangulated in the initial map.
The goal image then becomes a keyframe, and the map optimization refines its pose.
In contrast, we keep the goal image outside the map.
Every keyframe adds its 2D--3D matches to one correspondence set, and PnP on this set is solved again as the map grows (\cref{sec:goal_localization,sec:app_goal_localization}).
Their design has three consequences.
(i) The goal must be in view at the start, since the registration needs matches with the first image. Ours makes its first estimate from any keyframe, so the robot can explore until the goal comes into view.
(ii) Their system keeps one goal pose, which takes part in the map optimization as a keyframe. Ours keeps several hypotheses and judges each before the robot chases it or stops at it (\cref{method:judging-goal-estimates,method:belief-Exploration}). It uses only the output of SLAM, so a wrong goal estimate changes neither the map nor the robot pose.
(iii) Their controller is built for a differential-drive robot and ends by turning in place to the goal heading, which a car cannot do. Their tests start 1.1 to 2.1\,m from the goal.
The closest row of \cref{tab:main-results} is VC + CH (no classifier), which drives to the newest goal estimate from the SLAM map without judging it.
It is not their method, since it uses our PnP, our stereo SLAM and our controller.
\OurMethod outperforms this row on Courtyard (73.2$\rightarrow$84.3) and differs little on Cathedral (76.0$\rightarrow$77.7).

\subsection{Image-goal navigation}
\label{app:other-imagenav}
In image-goal navigation, the robot is also given a goal image.
We explain why only SLING is in \cref{tab:main-results} and how the benchmarks of the other methods differ from ours.
We then report three experiments, their agents in our scenes, \OurMethod on SLING's benchmark, and both last miles behind newer agents.

\noindent\textbf{Why only SLING.}
\label{app:why-sling}
We do not compare exploration policies (\cref{sec:setup}).
Every row of \cref{tab:main-results} explores with VC, so the rows differ only in the method that drives to the goal after exploration.
The image-goal agents that SLING reviews address the other part. In SLING's words, ``the works included above focus primarily on goal discovery''~\cite{wasserman2022lastmile}.
A prior method therefore fits our comparison only if its last mile is separate from its explorer and outputs an explicit metric goal estimate that another controller can drive to.
SLING does.
Its paper runs the same last mile behind four explorers, and on its real robot a model predictive controller drives to its estimate.
We run it behind VC, keep the full pose of its PnP solve and give that pose to the controller of our car (\cref{app:baselines}).
End-to-end agents such as FGPrompt~\citeS{sun2023fgprompt}, REGNav~\citeS{li2025regnav}, RFSG~\citeS{feng2025image}, OVRL-V2~\citeS{yadav2023ovrlv2}, DEBiT~\citeS{bono2023endtoend}, VGM~\citeS{kwon2021visual} and TSGM~\citeS{kim2022topological} do not.
One learned policy searches for the goal and approaches it, and outputs an action at each step.
Such an agent has no separate part that could follow VC, and it gives our controller no goal estimate to drive to.
The other methods do not fit for other reasons.
AnyImageNav~\cite{deng2026anyimagenav} and IGL-Nav~\cite{guo2025iglnav} estimate the goal pose but had not released code in November 2026, and \cref{sec:robust} uses our rebuild of the goal localizer of AnyImageNav.
LiteVLoc~\cite{jiao2024litevloc} and GS-PRM~\cite{siddique2026gsprm} localize in a map built before the run, whereas every drive here starts without a map.
Li \etal~\cite{li2019general,li2022bridging} released no code (\cref{app:other-vs}).
Mod-IIN~\cite{krantz2023navigating}, IEVE~\cite{lei2024instance} and GOAT~\cite{chang2024goat} address instance image-goal navigation, in which the robot must reach the object that the goal image shows rather than the camera pose of the image.

\noindent\textbf{Benchmark differences.}
These agents are trained and tested in Habitat~\citeS{savva2019habitat} on indoor scans.
Their benchmarks differ from ours in four ways.
(i) In Habitat an agent that runs into an obstacle can slide along it~\citeS{savva2019habitat}. This setting is on by default, and FGPrompt keeps it on~\citeS{monaci2026matter}.
With sliding off in training and testing, the success of an agent of the FGPrompt architecture decreases from 83.6\% to 31.7\%, and that of DEBiT from 90.5\% to 81.7\%~\citeS{monaci2026matter}.
In our simulator a collision ends the drive (\cref{app:sim-map}).
(ii) Their actions are a 0.25\,m step forward and a turn in place by 30\textdegree{} (FGPrompt) or 10\textdegree{} (VGM), whereas a car changes its heading only while it moves.
(iii) Each action counts as one step, as here, but SPL counts only the path length, so a turn in place does not lower SPL. VGM and TSGM also take a panorama as input at every step, whereas our robot has one 90\textdegree{} view.
(iv) A stop within 1\,m of the goal at any heading is a success, whereas a drive here succeeds only within 0.5\,m and 15\textdegree{} of the goal pose.

\begin{table}[t]
\caption{\textbf{Habitat agents rarely reach the goal pose in our scenes.} Cases 1 to 20 of \cref{tab:main-results}, three drives per case and agent (60 drives). Each agent keeps its own sensors, actions and weights, turns in place, slides along obstacles and has 500 actions. Own rule: it stops within 1\,m of the goal at any heading. Pose rule: within 0.5\,m and 15\textdegree, as in \cref{tab:main-results}. Last two rows: the drives of \cref{tab:main-results} on the same 20 cases (one per case, no sliding).}
\label{tab:other-agents}
\centering
\small
\setlength{\tabcolsep}{4pt}
\begin{tabular}{@{}lcccc@{}}
\toprule
 & \multicolumn{2}{c}{Courtyard} & \multicolumn{2}{c}{Cathedral} \\
\cmidrule(lr){2-3}\cmidrule(l){4-5}
Agent & Own rule & Pose rule & Own rule & Pose rule \\
\midrule
FGPrompt~\citeS{sun2023fgprompt} & 23/60 & 6/60 & 8/60 & 1/60 \\
REGNav~\citeS{li2025regnav} & 20/60 & 5/60 & 7/60 & 0/60 \\
RFSG~\citeS{feng2025image} & 16/60 & 8/60 & 4/60 & 0/60 \\
NRNS~\cite{hahn2021nrns} & 0/60 & 0/60 & 0/60 & 0/60 \\
VGM~\citeS{kwon2021visual} & 0/60 & 0/60 & 0/60 & 0/60 \\
TSGM~\citeS{kim2022topological} & 0/60 & 0/60 & 0/60 & 0/60 \\
\midrule
VC + SLING & -- & 17/20 & -- & 11/20 \\
\OurMethod & -- & 19/20 & -- & 15/20 \\
\bottomrule
\end{tabular}
\end{table}

\noindent\textbf{Habitat agents in our scenes.}
Even between two datasets of indoor scans, Savva \etal~\citeS{savva2019habitat} report that nearly all of their point-goal agents perform worse when trained on one and tested on the other, and that the performance of agents with RGB input degrades significantly.
Our scenes are Gaussian Splatting reconstructions of a courtyard and a cathedral.
Nonetheless, we ran six of the image-goal agents in both scenes with their released weights, their own actions and sliding (\cref{tab:other-agents}).
FGPrompt, REGNav and RFSG stop within 1\,m in at most 23 of 60 drives and reach the goal pose in at most 8.
NRNS, VGM and TSGM succeed in none, by either rule.
On the same cases, \OurMethod reaches the goal pose in 19 (Courtyard) and 15 (Cathedral) of 20 drives.

\noindent\textbf{SLING's Gibson benchmark.}
We also compare on SLING's own benchmark, image-goal navigation on the Gibson-curved episodes of NRNS~\cite{hahn2021nrns} in Gibson~\cite{xia2018gibson} scans.
A published explorer searches until the goal is in view, and a last mile then drives to it.
Only the last mile and its sensors differ, SLING's released code or \OurMethod, on the same episodes, behind the same explorers and with the same scoring.
We use 167 of SLING's 3{,}000 episodes, four per house and difficulty class in 14 houses (less one whose start does not fit the robot body).
A drive succeeds when the robot stops within 1\,m of the goal in at most 500 steps, as in SLING.
All methods share one body and SLING's actions, a 0.25\,m step forward or a turn in place by 15\textdegree{} (NRNS-GD, Straight-GD) or 30\textdegree{} (DDPPO-GD, OVRL-GD), and every action is one step.
SLING uses RGB-D and the exact pose, with the field of view its code sets for each explorer (120\textdegree{} or 90\textdegree).
\OurMethod uses 90\textdegree{} stereo RGB and estimates its pose with ORB-SLAM3~\cite{campos2021orbslam3}.
Its planner uses the true floor map within its field of view, in place of a LiDAR scan.
Its settings were chosen on 39 episodes from training houses and then frozen.

\begin{figure*}[t]
\centering
\includegraphics[width=\linewidth]{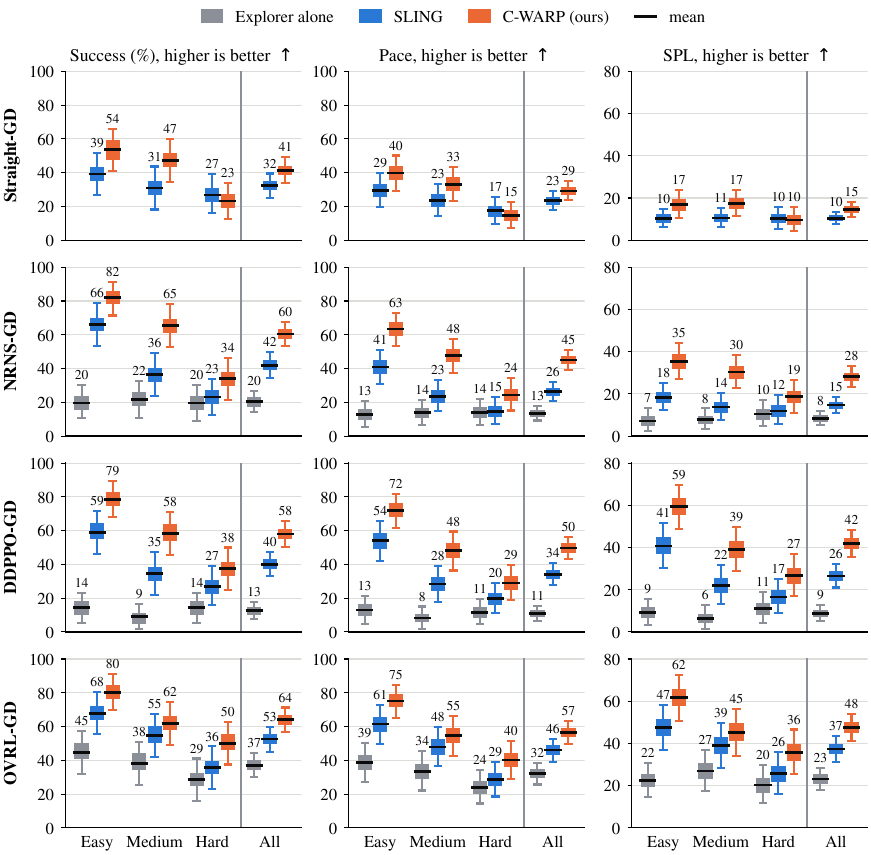}
\caption{\textbf{SLING and \OurMethod with 95\% intervals} on the episodes of \cref{tab:gib-sling}, one row per explorer.
Box: bootstrap distribution of the mean over episodes (10{,}000 resamples). Dark line and number: mean. Box: middle 50\%. Whiskers: 95\% interval. Straight-GD has no stop of its own, so it has no explorer-alone box.}
\label{fig:gib-ci}
\end{figure*}

Our runs of SLING's code are within 2.2 points of its reported success overall (\cref{tab:gib-sling}).
\OurMethod succeeds more often than SLING behind every explorer. Paired over episodes, the gain is $+18.6$ $[+12.0, +25.1]$ behind NRNS-GD, $+18.0$ $[+11.4, +24.6]$ behind DDPPO-GD, $+11.4$ $[+5.4, +17.4]$ behind OVRL-GD and $+9.0$ $[+1.2, +16.8]$ behind Straight-GD (95\% intervals, \cref{fig:gib-ci}).
The exception is the hard Straight-GD episodes, where SLING is higher on all three metrics, but the success difference, $-3.6$ $[-14.3, +7.1]$, is not resolved.

\begin{table*}[t]
\caption{\textbf{SLING's Gibson experiment with \OurMethod added.} 167 Gibson-curved episodes of NRNS~\cite{hahn2021nrns}, in the layout of Table~1 of SLING~\cite{wasserman2022lastmile} with Pace~\cite{mishkin2019benchmarking} added. In parentheses: the value SLING reports on 3{,}000 episodes. Bold: the better of SLING and \OurMethod behind the same explorer.}
\label{tab:gib-sling}
\centering
\footnotesize
\setlength{\tabcolsep}{2.6pt}
\begin{tabular}{@{}l lll lll lll lll@{}}
\toprule
 & \multicolumn{3}{c}{Overall} & \multicolumn{3}{c}{Easy} & \multicolumn{3}{c}{Medium} & \multicolumn{3}{c}{Hard} \\
\cmidrule(lr){2-4}\cmidrule(lr){5-7}\cmidrule(lr){8-10}\cmidrule(l){11-13}
Method & Succ $\uparrow$ & Pace $\uparrow$ & SPL $\uparrow$ & Succ $\uparrow$ & Pace $\uparrow$ & SPL $\uparrow$ & Succ $\uparrow$ & Pace $\uparrow$ & SPL $\uparrow$ & Succ $\uparrow$ & Pace $\uparrow$ & SPL $\uparrow$ \\
\midrule
NRNS~\cite{hahn2021nrns}
 & 20.4\rep{21.7} & 13.4 & 8.4\rep{8.1} & 19.6\rep{31.4} & 12.7 & 7.2\rep{10.7} & 21.8\rep{22.0} & 13.8 & 7.7\rep{8.2} & 19.6\rep{11.9} & 13.9 & 10.4\rep{5.4} \\
\addlinespace
SLING + Straight-GD
 & 32.3\rep{31.0} & 23.4 & 10.4\rep{12.8} & 39.3\rep{39.2} & 29.4 & 10.4\rep{14.3} & 30.9\rep{33.0} & 23.5 & 10.6\rep{14.3} & \textbf{26.8}\rep{21.0} & \textbf{17.4} & \textbf{10.2}\rep{9.9} \\
\OurMethod + Straight-GD
 & \textbf{41.3} & \textbf{29.2} & \textbf{14.5} & \textbf{53.6} & \textbf{39.7} & \textbf{16.8} & \textbf{47.3} & \textbf{33.2} & \textbf{17.3} & 23.2 & 14.7 & 9.6 \\
\addlinespace
DDPPO-GD
 & 12.6 & 10.9 & 8.9 & 14.3 & 13.1 & 9.1 & 9.1 & 8.2 & 6.4 & 14.3 & 11.4 & 11.0 \\
SLING + DDPPO-GD
 & 40.1\rep{37.9} & 34.1 & 26.5\rep{22.8} & 58.9\rep{52.2} & 54.0 & 40.8\rep{32.7} & 34.5\rep{42.2} & 28.4 & 22.0\rep{25.2} & 26.8\rep{19.4} & 19.7 & 16.5\rep{10.5} \\
\OurMethod + DDPPO-GD
 & \textbf{58.1} & \textbf{49.7} & \textbf{41.8} & \textbf{78.6} & \textbf{72.0} & \textbf{59.5} & \textbf{58.2} & \textbf{48.2} & \textbf{39.1} & \textbf{37.5} & \textbf{29.0} & \textbf{26.7} \\
\addlinespace
SLING + NRNS-GD
 & 41.9\rep{43.5} & 26.3 & 14.7\rep{15.1} & 66.1\rep{58.7} & 40.9 & 18.4\rep{17.4} & 36.4\rep{47.0} & 23.5 & 13.8\rep{17.4} & 23.2\rep{25.0} & 14.6 & 11.9\rep{10.5} \\
\OurMethod + NRNS-GD
 & \textbf{60.5} & \textbf{45.1} & \textbf{28.1} & \textbf{82.1} & \textbf{63.4} & \textbf{35.4} & \textbf{65.5} & \textbf{47.6} & \textbf{30.3} & \textbf{33.9} & \textbf{24.4} & \textbf{18.6} \\
\addlinespace
OVRL-GD
 & 37.1\rep{45.6} & 32.1 & 23.2\rep{28.0} & 44.6\rep{53.6} & 38.8 & 22.4\rep{31.7} & 38.2\rep{47.6} & 33.6 & 26.9\rep{30.2} & 28.6\rep{35.6} & 24.0 & 20.3\rep{21.9} \\
SLING + OVRL-GD
 & 52.7\rep{54.8} & 46.0 & 37.4\rep{37.3} & 67.9\rep{65.4} & 61.4 & 47.4\rep{45.7} & 54.5\rep{59.5} & 47.9 & 38.9\rep{40.6} & 35.7\rep{39.6} & 28.8 & 25.8\rep{25.5} \\
\OurMethod + OVRL-GD
 & \textbf{64.1} & \textbf{56.6} & \textbf{47.6} & \textbf{80.4} & \textbf{75.1} & \textbf{61.7} & \textbf{61.8} & \textbf{54.5} & \textbf{45.2} & \textbf{50.0} & \textbf{40.2} & \textbf{35.8} \\
\bottomrule
\end{tabular}
\end{table*}

\begin{table*}[t]
\caption{\textbf{SLING lowers the success and SPL of newer agents, and \OurMethod changes them by amounts the sample does not resolve.} 150 sampled Gibson test episodes (50 per class). Success by walking distance on the navigation mesh, as these agents report it.}
\label{tab:gib-modern}
\centering
\footnotesize
\setlength{\tabcolsep}{5pt}
\begin{tabular}{@{}l ccc ccc ccc ccc@{}}
\toprule
 & \multicolumn{3}{c}{Overall} & \multicolumn{3}{c}{Easy} & \multicolumn{3}{c}{Medium} & \multicolumn{3}{c}{Hard} \\
\cmidrule(lr){2-4}\cmidrule(lr){5-7}\cmidrule(lr){8-10}\cmidrule(l){11-13}
Method & Succ $\uparrow$ & Pace $\uparrow$ & SPL $\uparrow$ & Succ $\uparrow$ & Pace $\uparrow$ & SPL $\uparrow$ & Succ $\uparrow$ & Pace $\uparrow$ & SPL $\uparrow$ & Succ $\uparrow$ & Pace $\uparrow$ & SPL $\uparrow$ \\
\midrule
FGPrompt~\citeS{sun2023fgprompt} & 95.3 & 82.1 & 69.0 & 98.0 & 88.9 & 69.7 & 96.0 & 87.5 & 78.6 & 92.0 & 70.1 & 58.8 \\
SLING + FGPrompt & 86.0 & 73.8 & 63.8 & 90.0 & 82.9 & 69.0 & 78.0 & 70.8 & 63.7 & 90.0 & 67.5 & 58.6 \\
\OurMethod + FGPrompt & 92.7 & 79.8 & 68.2 & 96.0 & 89.7 & 76.2 & 92.0 & 83.0 & 72.5 & 90.0 & 66.6 & 55.8 \\
\addlinespace
REGNav~\citeS{li2025regnav} & 92.0 & 80.9 & 69.7 & 96.0 & 89.4 & 75.6 & 94.0 & 84.2 & 72.4 & 86.0 & 69.1 & 61.1 \\
SLING + REGNav & 81.3 & 71.2 & 63.6 & 86.0 & 80.5 & 72.5 & 78.0 & 69.6 & 60.9 & 80.0 & 63.5 & 57.3 \\
\OurMethod + REGNav & 92.7 & 81.2 & 72.2 & 94.0 & 88.5 & 78.4 & 94.0 & 84.0 & 74.2 & 90.0 & 71.2 & 63.9 \\
\addlinespace
RSRNav~\citeS{qin2026rsrnav} & 92.7 & 79.4 & 69.2 & 96.0 & 90.6 & 78.8 & 96.0 & 82.3 & 72.4 & 86.0 & 65.2 & 56.3 \\
SLING + RSRNav & 84.0 & 71.2 & 62.2 & 92.0 & 86.7 & 76.5 & 80.0 & 67.3 & 58.9 & 80.0 & 59.6 & 51.0 \\
\OurMethod + RSRNav & 92.0 & 79.4 & 70.3 & 96.0 & 90.6 & 80.4 & 96.0 & 83.0 & 74.6 & 84.0 & 64.6 & 55.9 \\
\bottomrule
\end{tabular}
\end{table*}

\begin{table}[t]
\caption{Paired SPL difference to the agent alone on the 150 episodes of \cref{tab:gib-modern}. Interval: 95\% bootstrap over episodes. Gained / lost: episodes whose success changed.}
\label{tab:gib-paired}
\centering
\small
\setlength{\tabcolsep}{4pt}
\begin{tabular}{@{}lrcr@{}}
\toprule
Pair & $\Delta$SPL & 95\% interval & Gained / lost \\
\midrule
SLING + FGPrompt & $-5.2$ & $[-9.6,\,-1.0]$ & 0 / 14 \\
\OurMethod + FGPrompt & $-0.7$ & $[-4.2,\,+2.8]$ & 0 / 4 \\
SLING + REGNav & $-6.1$ & $[-10.7,\,-2.0]$ & 0 / 16 \\
\OurMethod + REGNav & $+2.4$ & $[-0.2,\,+4.8]$ & 2 / 1 \\
SLING + RSRNav & $-7.0$ & $[-11.2,\,-3.2]$ & 0 / 13 \\
\OurMethod + RSRNav & $+1.2$ & $[-1.2,\,+3.4]$ & 0 / 1 \\
\bottomrule
\end{tabular}
\end{table}

\noindent\textbf{Newer works.}
More recent agents succeed in most episodes of the indoor Gibson benchmark.
With their released weights, FGPrompt, REGNav and RSRNav~\citeS{qin2026rsrnav} succeed in 92.4, 92.0 and 90.4\% of the 4{,}200 Gibson test episodes, and in 95.3, 92.0 and 92.7\% of a fixed sample of 150 of them, 50 per difficulty class (\cref{tab:gib-modern}).
However, in our scenes FGPrompt and REGNav stop within 1\,m of the goal, their own rule, in only 23 and 20 of 60 drives on Courtyard and 8 and 7 on Cathedral (\cref{tab:other-agents}).
We ran each agent with SLING's last mile and with \OurMethod on the same 150 Gibson episodes.
SLING was not tested with these agents, so we attached its released code unchanged.
At every step that the agent drives, SLING solves for the goal from the current view, and once it accepts a solve, its local planner drives to that goal and then stops.
SLING lowers success by 8.7 to 10.7 points and SPL by 5.2 to 7.0 points, with every SPL interval below zero (\cref{tab:gib-paired}).
With SLING, 13 to 16 episodes per agent change from success to failure, and none changes from failure to success.
In all 43 of these episodes SLING itself stopped, 1.0 to 5.2\,m of walking distance from the goal.
In contrast, with \OurMethod 6 episodes change from success to failure (4 with FGPrompt, 1 with REGNav and 1 with RSRNav) and 2 change from failure to success.
Thus, fewer episodes fail with \OurMethod than with SLING for every agent (11 to 12 against 21 to 28 of 150).
Nonetheless, the sample does not resolve a difference between \OurMethod and the agent alone, since at most four episodes per agent change (last column of \cref{tab:gib-paired}) and every SPL interval of \OurMethod contains zero.

\noindent\textbf{Limitations.}
The Gibson runs use 167 and 150 episodes with one run per method, against 3{,}000 episodes and three seeds in SLING.
OVRL-GD alone reaches 37.1\% here against 45.6\% reported. The cause is unknown, and it does not affect the comparison, since SLING and \OurMethod drive behind the same explorer.

\arxivor{}{}%

\end{document}